\documentclass[10pt,twocolumn,letterpaper]{article}
\PassOptionsToPackage{table}{xcolor}

\usepackage[pagenumbers]{cvpr} 
\usepackage{graphicx} 
\usepackage{multirow}
\usepackage{multicol}
\usepackage{booktabs}
\usepackage{amsmath,amssymb,amsfonts}
\usepackage{algorithmic}
\usepackage{textcomp}
\usepackage{pifont}
\usepackage{wrapfig}
\usepackage{float}
\usepackage{stmaryrd}
\usepackage{tabularx}
\usepackage{adjustbox}

\definecolor{cvprblue}{rgb}{0.21,0.49,0.74}
\usepackage[pagebackref,breaklinks,colorlinks,allcolors=cvprblue]{hyperref}

\ifdefined\pdfobjcompresslevel
\fi

\def\confName{CVPR}
\def\confYear{2027}

\title{EMDiT: A Multimodal Diffusion Transformer for Unified EEG Decoding}

\author{
  \textbf{Weihao Li}$^{1}$\thanks{Equal contribution.} \quad
  \textbf{Jiaxin Qi}$^{2}$\footnotemark[1] \quad
  \textbf{Shaofeng Zhang}$^{1}$ \quad
  \textbf{Xinting Hu}$^{1}$ \\
  $^{1}$University of Science and Technology of China \\
  $^{2}$Computer Network Information Center (CNIC) of the Chinese Academy of Sciences (CAS)
}

\begin{document}
\maketitle
\begin{abstract}
A fundamental challenge in EEG-based brain-computer interfaces (BCIs) is to model the relationships among stimulus-evoked neural responses, perceived visual content, and natural language. However, existing frameworks typically treat EEG image reconstruction and EEG captioning as separate tasks, training task-specific models independently and leaving shared image--text semantics underexploited. To address this limitation, we propose \textbf{EMDiT}, a unified conditional-generation framework that jointly models both tasks within one backbone. Specifically, EMDiT first learns an image-text-aligned EEG representation via contrastive learning, and then projects the aligned EEG, image, and text features as separate token streams into a joint image-text space in a multi-stream MM-DiT. Modeled through cross-modal attention and mask-conditioned generation, this shared space enables text supervision to enforce semantic fidelity in image reconstruction and visual features to enrich EEG captions with fine-grained details. Experiments on THINGS-EEG show that a single EMDiT model achieves state-of-the-art performance on both tasks, surpassing dedicated single-task models. Controlled ablations further confirm that coupling visual features with textual features in this joint space mutually boosts both tasks over single-modality decoding without extra recordings. Our code is available at {\hypersetup{urlcolor=black}\urlstyle{same}\url{https://github.com/L-23-git/EMDiT}}.
\end{abstract}
    
\section{Introduction}
\label{sec:intro}

Decoding perceived visual content from non-invasive neural activity is a central goal in brain-computer interfaces (BCIs) and cognitive neuroscience. Electroencephalography (EEG) is attractive for this purpose because it is portable, low-cost, and records neural activity at millisecond resolution. EEG visual decoding encompasses two representative tasks: EEG image reconstruction and EEG captioning. In a typical experiment, subjects view natural images while their neural responses are recorded; natural-language descriptions of each image are generated by a large language model from the image content. The paired EEG, image, and caption data provide a common basis for both tasks: EEG image reconstruction seeks to recover the visual appearance and spatial structure of the viewed image from the EEG response, whereas EEG captioning seeks to generate a natural-language description of the viewed image, including its objects, attributes, and relations. Because an image presents visual appearance while its natural-language description expresses the corresponding high-level semantics, modeling their correspondence in a shared image-text space provides a unified visual-semantic basis for both EEG decoding tasks.

\begin{figure}[t]
  \centering
  \includegraphics[width=\linewidth]{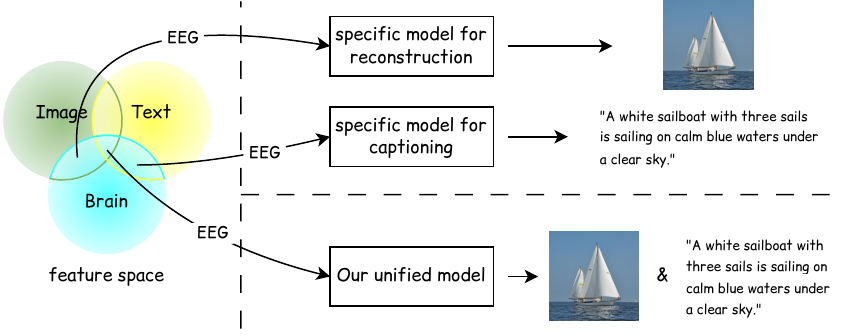}
  \caption{Comparison of task-specific EEG decoding pipelines and the proposed EMDiT. Conventional pipelines typically rely on two independent task-specific models that map EEG into either an image feature space or a text feature space. In contrast, EMDiT unifies EEG, image, and text modeling within a joint image-text space and handles both tasks with a single model, enabling visual and linguistic supervision to be exploited jointly.}
  \label{fig:emdit_overview}
\end{figure}

Despite this shared image-text basis, prior EEG work mostly develops image reconstruction and captioning separately. In image reconstruction, methods such as ATM, AVDE, and ENIGMA~\cite{li2024eeggd, dai2026avde, kneeland2026enigma} align EEG with pretrained visual embeddings and decode images using diffusion or autoregressive models. Supervised primarily by the image target without explicit text-side constraints, they often produce visually plausible reconstructions whose semantic content remains inconsistent with the original image. In EEG captioning, RealMind~\cite{li2025realmind} incorporates both visual and textual supervision, but applies them to different components: the EEG encoder is trained with visual targets, while the caption-generation adapter is trained with text. This separation keeps the EEG representation outside joint image-text alignment, and the model may generate fluent captions containing hallucinated or missing attributes. Existing methods thus operate within task-specific single-modality spaces and leave the shared image-text correspondence unexploited.

To address this gap, we introduce EMDiT, a unified framework that first aligns EEG with image-text representations and then jointly models EEG image reconstruction and EEG captioning in a multi-stream multimodal diffusion transformer (MM-DiT)~\cite{esser2024mmdit}. Specifically, a learnable linear projection after a frozen image encoder maps visual features into an image-text alignment space to match frozen text features via image-text contrastive learning, and an EEG encoder maps each neural response into this alignment space to match the resulting visual-semantic targets. The multi-stream MM-DiT then projects the aligned EEG feature together with the image and text features into a joint image-text space implemented as modality-specific token streams, where joint cross-modal attention enables information exchange across streams.

Within this joint space, a visibility mask controls which streams participate in attention and a target mask specifies the streams to be generated; together, they define the observed and generated modalities for each task. Operating as a conditional diffusion model, the MM-DiT keeps observed streams clean and predicts the noise for each noised target stream under the mask conditions. Since task switching only changes this mask configuration, EEG image reconstruction and EEG captioning can share the same diffusion backbone without task-specific branches. This common generative process enables image and text targets to interact within the MM-DiT joint image-text space, allowing text supervision to constrain visual generation and image information to provide visual grounding for text generation. Finally, pretrained decoders convert the generated image and text features into images and captions, and the same mask-conditioned mechanism further supports joint image-text generation from EEG and feature-level EEG reconstruction from image or text conditions.

We conduct extensive experiments on THINGS-EEG, comparing EMDiT with representative methods under a unified evaluation protocol for both image reconstruction and EEG captioning. EMDiT achieves state-of-the-art image reconstruction performance and produces fluent, visually grounded EEG captions. Controlled comparisons isolate the effect of the joint image-text space: adding the text stream improves high-level reconstruction over image-only decoding, while adding the image stream improves captioning over text-only decoding. These results establish the effectiveness of joint image-text modeling; our contributions are threefold:
\begin{itemize}
    \item \textbf{Joint image-text space in MM-DiT.} We construct a joint image-text space within a multi-stream MM-DiT, where EEG, image, and text streams interact through modality-specific tokens and cross-modal attention.
    \item \textbf{Unified mask-conditioned generation.} A single backbone supports both EEG image reconstruction and EEG captioning, as well as bidirectional EEG-image, EEG-text, and image-text mappings, without task-specific branches.
    \item \textbf{Empirical insight.} Controlled ablations show that MM-DiT's joint image-text space improves high-level reconstruction and captioning relative to image-only and text-only variants, respectively.
\end{itemize}

\section{Related Work}
\label{sec:related_work}

\subsection{EEG-Based Visual Decoding and Brain Captioning}
EEG-based visual decoding has progressed from closed-set classification to subject-specific zero-shot image reconstruction.
ATM, AVDE, and ENIGMA align EEG with pretrained visual embeddings and decode images using diffusion or autoregressive models~\cite{li2024eeggd,dai2026avde,kneeland2026enigma}; however, they are supervised primarily by visual targets and lack explicit language constraints, which can leave reconstructions semantically inconsistent with the original image.
CognitionCapturer trains a separate EEG encoder for each of the image, text, and depth modalities, with text and depth inputs obtained from the stimulus image. The resulting EEG features are aligned in separate modality-specific spaces; image and text supervision are not used to jointly constrain EEG within a single shared representation, which can also result in poorer semantic fidelity~\cite{zhang2024cognition}.
In contrast, EEG captioning remains much less explored. RealMind uses image and text information, but does not model them jointly: its EEG encoder is trained under visual supervision, while text supervision is applied to the adapter for caption generation. Image and text do not jointly constrain the EEG representation, and generated captions can be linguistically fluent but may contain hallucinated or missing attributes~\cite{li2025realmind}.
Overall, existing EEG methods treat image reconstruction and captioning as separate paradigms and overlook cross-modal information in a joint image-text space.
To address this limitation, we construct a joint image-text space in a multi-stream MM-DiT, where image and text supervision jointly constrain the EEG representation and the two decoding tasks share one backbone.

\subsection{Unified Multimodal Brain Decoding}
Unified multimodal brain decoding has mainly been explored with fMRI.
UniBrain unifies image reconstruction and captioning in one latent diffusion model; its multimodal ablations show complementary benefits from image and text conditions~\cite{mai2023unibrain}.
Mind-Omni maps fMRI, image, and text to shared discrete tokens and applies discrete diffusion to seven encoding and decoding tasks; its unified formulation shows that inter-task synergies improve performance across tasks~\cite{lu2026mindomni}.
These results raise the question of whether unified modeling can similarly benefit EEG through complementary image-text supervision and inter-task synergy. However, these designs cannot be directly transferred to EEG, which has more limited spatial localization, lower SNR, and greater subject variability than fMRI.
We therefore investigate a unified EEG formulation that aligns EEG, image, and text in a joint image-text space and handles both reconstruction and captioning within one backbone.

\subsection{Multimodal Diffusion Transformers}
Diffusion transformers replace convolutional denoisers with transformer backbones for scalable latent generation~\cite{peebles2023dit}.
UniDiffuser models unconditional, conditional, and joint image-text distributions within one transformer~\cite{bao2023unidiffuser}, while MM-DiT preserves modality-specific token streams and couples them through joint attention~\cite{esser2024mmdit}.
These models support flexible conditional and joint generation when each modality is already encoded as a well-defined latent or token sequence.
Whether EEG satisfies this representation premise remains to be established: no standardized image-like latent representation is currently available, and existing EEG tokenizers remain limited by data scale and signal quality.
Adapting MM-DiT to EEG further requires defining how raw EEG is aligned with image and text and how visibility and target masks coordinate reconstruction and captioning.
These open questions motivate our design: EMDiT first learns an image-text-aligned EEG representation, then models the aligned EEG, image, and text features as modality-specific streams in a multi-stream MM-DiT.

\section{Method}
\label{sec:method}

Given an EEG trial \(X\) recorded while a subject views an image \(I\), EMDiT takes the trial together with the viewed image and its caption \(C\) generated by a large language model.
Using these paired data, EMDiT first learns an image-text-aligned EEG representation and then constructs a joint image-text space in which the two tasks of EEG image reconstruction and EEG captioning are jointly modeled.
The framework consists of three stages.
Stage I learns an image-text alignment space and trains an EEG encoder to map neural activity into this space.
Stage II constructs the joint image-text space with a multi-stream MM-DiT~\cite{esser2024mmdit} and models conditional dependencies among the resulting EEG, image, and text features.
In Stage III, EMDiT predicts visual and textual features from EEG and uses pretrained decoders to convert these features into images and captions.
Feature-level EEG reconstruction can likewise be formulated as target-modality prediction without requiring an additional task-specific backbone.

\begin{figure*}[t]
  \centering
  \includegraphics[width=0.98\textwidth]{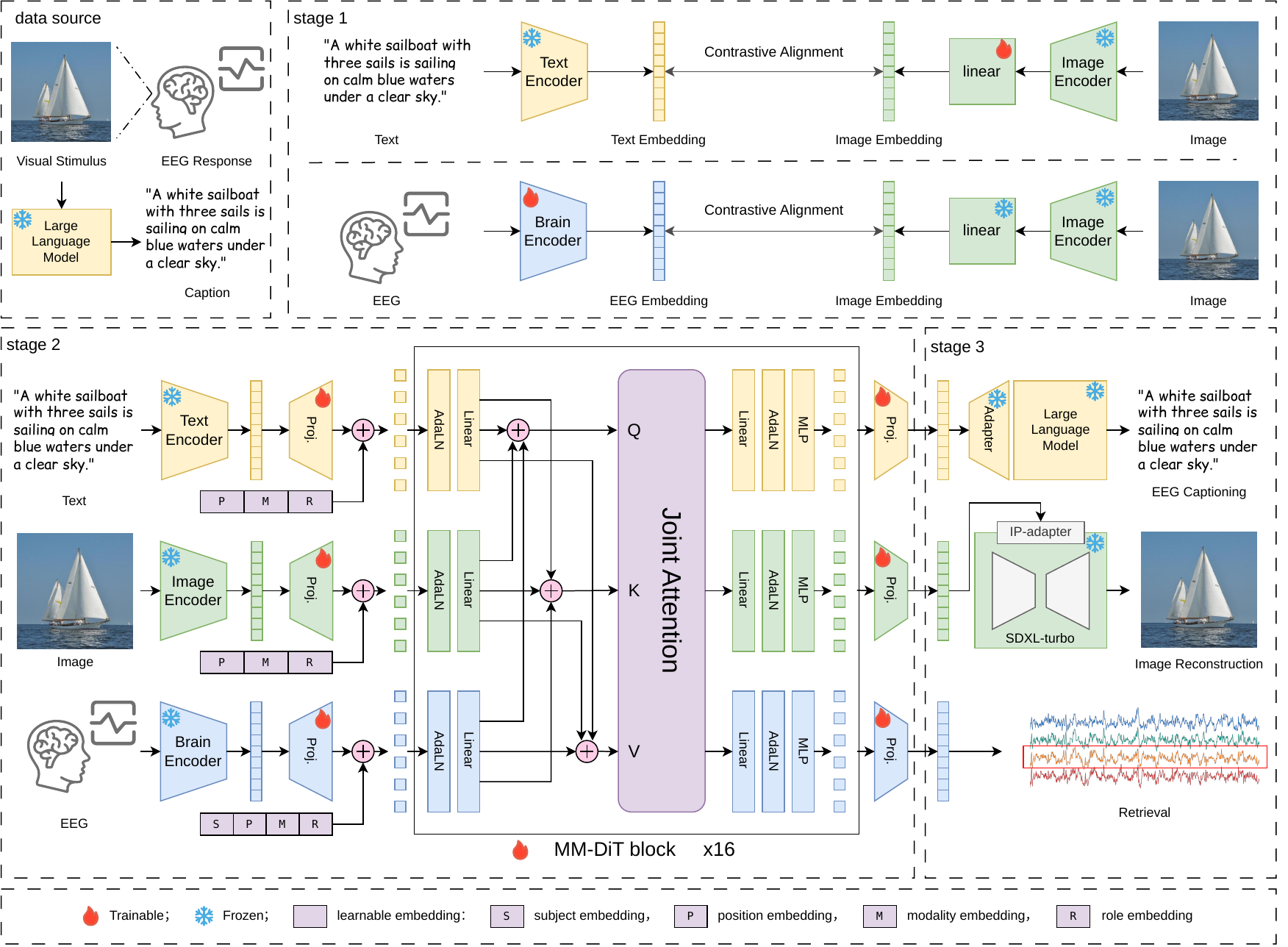}
  \caption{Overview of EMDiT.
  Frozen image and text encoders extract visual and linguistic features for contrastive alignment, and an EEG encoder maps neural responses into the resulting image-text alignment space.
  A multi-stream MM-DiT then constructs a joint image-text space, where the aligned EEG, image, and text features are represented as modality-specific token streams and jointly modeled through cross-modal attention.
  The same backbone supports EEG image reconstruction, EEG captioning, and feature-level EEG reconstruction within this joint image-text space, and pretrained decoders convert the generated image and text features into images or captions.}
  \label{fig:emdit_method}
\end{figure*}

\subsection{Learning Image-Text-Aligned EEG Representations}

For each image-caption pair $(I_i,C_i)$ in a mini-batch,
the frozen CLIP image and text encoders, $F_I$ and $F_T$,
extract visual features $v_i\!=\!F_I(I_i)$ and text features
$c_i\!=\!F_T(C_i)$, respectively~\cite{radford2021clip}.
We introduce a trainable linear projection $W_\phi$ that maps
each visual feature to $\bar v_i=W_\phi v_i$.
Denoting the projected image and text feature batches by
$\bar v$ and $c$, respectively, we optimize only $W_\phi$
using a symmetric image-text contrastive loss:
\begin{equation}
\mathcal L_{\mathrm{IT}}
=\mathcal L_{\mathrm{con}}^{\mathrm{sym}}(\bar v,c)
=\mathcal L_{\mathrm{con}}(\bar v,c)
+\mathcal L_{\mathrm{con}}(c,\bar v),
\end{equation}
where $\mathcal L_{\mathrm{con}}(\bar v,c)
\!=\!-\sum_i
\log\frac{e^{\cos(\bar v_i,c_i)}}
{\sum_j e^{\cos(\bar v_i,c_j)}}$
is the directional contrastive loss, $i,j$ index samples within
the mini-batch, and $\cos(\cdot,\cdot)$ denotes cosine similarity.
The reverse loss is obtained by exchanging the two feature batches.
The resulting image-text alignment space provides a semantic
target for EEG representation learning.


We then freeze $W_\phi$ and train an EEG encoder $G_\theta$
to extract EEG features $e_i\!=\!G_\theta(X_i,\sigma_i)$,
where $X_i$ is the EEG trial paired with image $I_i$ and
$\sigma_i$ denotes its subject identity.
We align the resulting EEG feature batch $e$ with $\bar v$
using a convex combination of symmetric contrastive and MSE losses:
\begin{equation}
\mathcal L_{\mathrm{EI}}
=\lambda\mathcal L_{\mathrm{con}}^{\mathrm{sym}}(e,\bar v)
+(1-\lambda)\mathcal L_{\mathrm{MSE}}(e,\bar v),
\end{equation}
where $\mathcal L_{\mathrm{MSE}}$ denotes the mean squared error
and $\lambda\in[0,1]$ balances the two losses.
We use ATM~\cite{li2024eeggd} as the EEG encoder in the final model.
As reported in Section~\ref{sec:ablation}, we compare ATM with
other EEG encoders and EEG foundation models under the same
alignment objective.
ATM achieves the best overall performance among the evaluated
models, supporting this choice.
The complete Stage I configuration is listed in Appendix Table~\ref{tab:supp_encoder_config}.

\subsection{Mask-Conditioned Multimodal Diffusion}

\noindent\textbf{Modality tokenization.} Let \(m\) index a modality in the fixed ordered set \(\{\mathrm{EEG},\mathrm{image},\mathrm{text}\}\), and let \(z_m\) denote its clean feature, with \(z_{\mathrm{EEG}}=e\), \(z_{\mathrm{image}}=v\), and \(z_{\mathrm{text}}=c\).
Two binary masks, $M^{\mathrm{vis}},M^{\mathrm{tgt}}\in\{0,1\}^{3}$, specify the participating and target modalities, respectively, in the fixed order EEG, image, and text.
We require \(M_m^{\mathrm{tgt}}\le M_m^{\mathrm{vis}}\) for every modality, so each target participates in attention.
Target streams satisfy \(M_m^{\mathrm{tgt}}=1\); condition streams satisfy \(M_m^{\mathrm{vis}}=1\) and \(M_m^{\mathrm{tgt}}=0\); and modalities with \(M_m^{\mathrm{vis}}=M_m^{\mathrm{tgt}}=0\) are masked.
The MM-DiT operates on these modality features, with sample indices omitted for clarity.
We retain $v$ for compatibility with the downstream image decoder,
while $\bar v$ serves as the target for EEG alignment.
For each modality \(m\), let \(u_m\) denote the actual input under the task masks:
\(u_m=z_m\) for a condition stream, a noisy version of \(z_m\) for a target stream,
and \(u_m=0\) as a placeholder for a masked modality.
A linear projection $W_m\in\mathbb R^{(L_m d)\times1024}$ maps this feature
to \(L_m\) tokens of width \(d\). The $\ell$-th input token is
\begin{equation}
h_{m,\ell}^{0}
=W_{m,\ell}u_m+r_{m,\ell}+b_m, \; \ell=1,\ldots,L_m,
\end{equation}
where $W_{m,\ell}\!\in\!\mathbb R^{d\times1024}$ is the $\ell$-th consecutive
$d$-row block of $W_m$, $r_{m,\ell}\!\in\!\mathbb R^d$ is the learnable
positional embedding, and \(b_m=\mu_m+\rho_m(y_m)+\mathbf1[m=\mathrm{EEG}]\,s(\sigma)\) aggregates the learnable modality embedding \(\mu_m\), the learnable role
embedding \(\rho_m(y_m)\), and the subject embedding \(s(\sigma)\), where
\(y_m\!\in\!\{\mathrm{condition},\mathrm{target}\}\) denotes the role of a
participating modality. For a masked modality, we use the condition-role
embedding as a placeholder.
The indicator in \(b_m\) restricts subject conditioning to the EEG stream.
Stacking these tokens as rows forms the modality stream; the tokens provide
attention slots derived from the same global feature.

\begin{figure*}[!t]
\centering
\includegraphics[width=\linewidth]{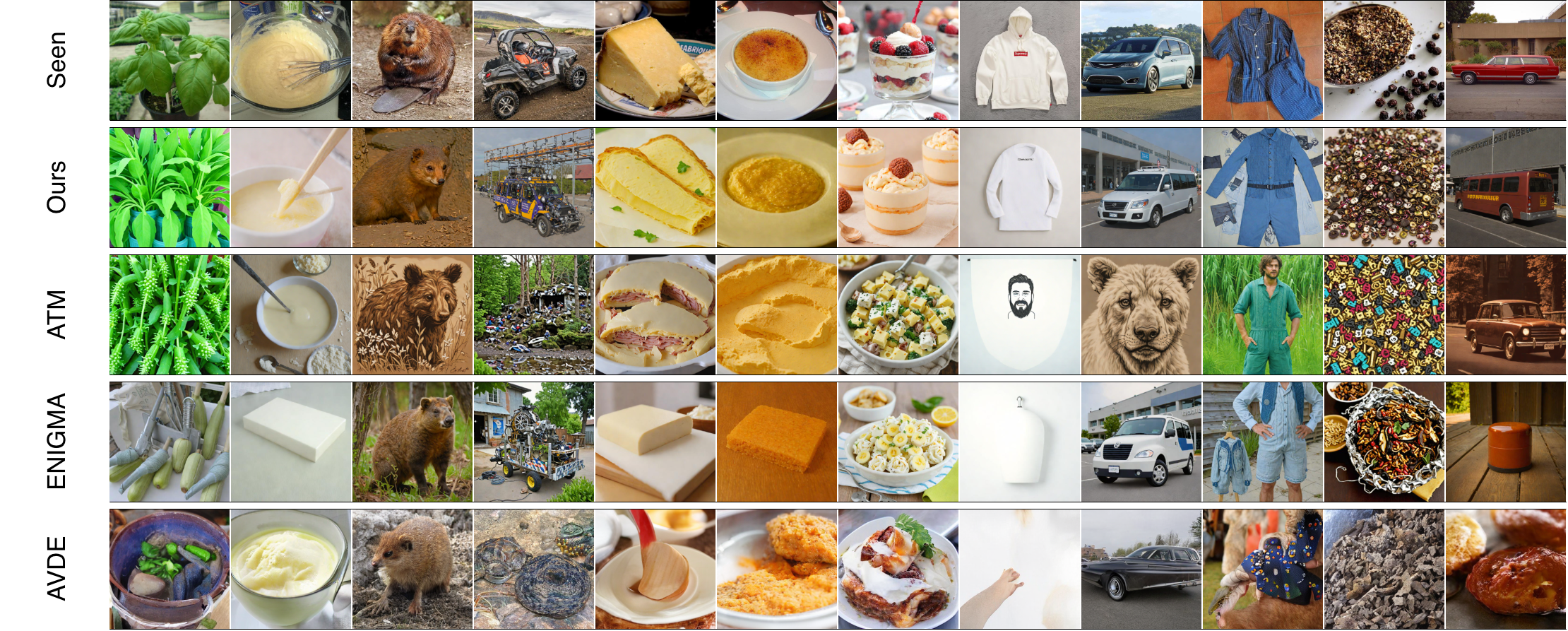}
\caption{Qualitative comparison of EEG image reconstruction on THINGS-EEG (subject sub-08). Representative ground-truth stimuli and reconstructions from the compared methods are shown. Our method better preserves the semantic content of the stimuli.}
\label{fig:reconstruction_results}
\end{figure*}

\noindent\textbf{Task masking.} Given these masks, let \(B\), \(I\), and \(T\) denote the EEG, image, and text modalities, respectively.
We sample with equal probability the six directed tasks
\(B\to I\), \(I\to B\), \(B\to T\), \(T\to B\), \(T\to I\), and \(I\to T\).
Each training task uses exactly one condition stream and one target stream; the third modality satisfies \(M_m^{\mathrm{vis}}=M_m^{\mathrm{tgt}}=0\) and receives no denoising loss.
The same modality-specific projections and backbone parameters are reused across tasks.
With probability $p_{\mathrm{drop}}$, we drop the condition stream by
setting its visibility bit to zero while leaving the target visible.
After condition dropping, only the target stream remains visible; this
supplies the condition-dropped branch for classifier-free guidance.

\noindent\textbf{Conditional denoising.} For a given task, we sample one diffusion timestep \(t\) and independent Gaussian noise \(\epsilon_m\) for the target modality \(m\) satisfying \(M_m^{\mathrm{tgt}}=1\).
Let \(\bar{\alpha}_t\) denote the cumulative noise-schedule coefficient at timestep \(t\).
Using the standard Gaussian forward process~\cite{ho2020ddpm}, the noisy target is \(z_m^t=\sqrt{\bar{\alpha}_t}z_m+\sqrt{1-\bar{\alpha}_t}\epsilon_m\).
Thus, the target stream uses \(u_m=z_m^t\) in the tokenization above.
Let \(U^t=(u_{\mathrm{EEG}},u_{\mathrm{image}},u_{\mathrm{text}})\) denote the concatenated actual inputs to the MM-DiT; this tuple contains one clean condition feature, one noisy target feature, and one masked slot.
The MM-DiT receives the resulting three token streams together with the masks and timestep.
Each transformer block maintains modality-specific LayerNorm, adaptive time modulation, QKV projections, and MLP parameters.
Let \(Q_m\), \(K_m\), and \(V_m\) denote the query, key, and value of modality \(m\), and define \(\bar{Q}=[Q_{\mathrm{EEG}},Q_{\mathrm{image}},Q_{\mathrm{text}}]\) and the concatenations \(\bar{K}\) and \(\bar{V}\) analogously; let \(d_k\) denote the head dimension.
These tensors have \(N=\sum_{m=1}^{3}L_m\) token slots.
Tokens belonging to visibility-masked modalities are excluded from key matching using an additive mask matrix \(M_p\in\{0,-\infty\}^{N\times N}\), whose \((i,j)\)-entry is \(-\infty\) when the key token \(j\) belongs to a modality \(m\) with \(M_m^{\mathrm{vis}}=0\), and \(0\) otherwise:
\begin{equation}
\operatorname{Attn}(\bar{Q},\bar{K},\bar{V})
=\operatorname{Softmax}
\left(\frac{\bar{Q}\bar{K}^\top}{\sqrt{d_k}}+M_p\right)\bar{V},
\end{equation}
The token slots of visibility-masked modalities are retained for tensor compatibility, but their outputs are excluded from loss computation and downstream prediction.
The attended representation is split back into modality-specific streams, followed by modality-specific output projections.

For the target stream \(m\) with \(M_m^{\mathrm{tgt}}=1\), the model predicts
the noise as
$\hat{\epsilon}_m
=f_\psi(U^t,M^{\mathrm{vis}},M^{\mathrm{tgt}},t)_m$.
We then obtain the clean-target estimate
$\hat{z}_m^0
=(z_m^t-\sqrt{1-\bar{\alpha}_t}\hat{\epsilon}_m)/
\sqrt{\bar{\alpha}_t}$.
To control when semantic regularization is applied, we define
\(\lambda_t=\lambda_{\mathrm{sem}}\mathbf{1}[\bar{\alpha}_t\ge\tau]\), where
\(\lambda_{\mathrm{sem}}\) controls the regularization strength, \(\tau\) is the
enabling threshold, and \(\mathbf{1}[\cdot]\) is the indicator function.
The overall training objective combines noise prediction with the semantic regularizer:
\begin{equation}
\mathcal{L}_{\mathrm{II}}
=\frac{1}{\sum_{m=1}^{3}M_m^{\mathrm{tgt}}}
\sum_{m=1}^{3}M_m^{\mathrm{tgt}}
\left[
\|\epsilon_m-\hat{\epsilon}_m\|_2^2
+\lambda_t\ell_m^{\mathrm{sem}}
\right],
\end{equation}
where
\(\ell_m^{\mathrm{sem}}
=(1-\beta)\left[1-\cos(\hat{z}_m^0,z_m)\right]
+\beta\mathcal{L}_{\mathrm{con}}^{\mathrm{sym}}(\hat{z}_m^0,z_m)\),
\(\cos(\cdot,\cdot)\) denotes cosine similarity,
\(\mathcal{L}_{\mathrm{con}}^{\mathrm{sym}}\) is the symmetric contrastive loss,
and \(\beta\in[0,1]\) balances the cosine and contrastive terms.

\noindent\textbf{Guided inference.} 

\begin{table*}[!t]
\centering
\caption{Quantitative comparison of image reconstruction from EEG and MEG signals. Results on THINGS-EEG are obtained on subject sub-08, while results on THINGS-MEG are averaged over the four subjects. Bold and underlined values denote the best and second-best results, respectively, for each metric within each dataset.}
\label{tab:eeg2image}

\begin{adjustbox}{max width=\textwidth}
\begin{tabular}{lccccccccc}
\toprule
\multirow{2}{*}{Method} & \multirow{2}{*}{Dataset}
& \multicolumn{2}{c}{Low-Level}
& \multicolumn{6}{c}{High-Level} \\
\cmidrule(lr){3-4}
\cmidrule(lr){5-10}
& & PixCorr\(\uparrow\) & SSIM\(\uparrow\)
& AlexNet(2)\(\uparrow\) & AlexNet(5)\(\uparrow\)
& Inception\(\uparrow\) & CLIP\(\uparrow\)
& EffNet-B\(\downarrow\) & SwAV\(\downarrow\) \\
    \midrule
        Benchetrit et al.~\cite{benchetrit2023brain}     & \multirow{5}{*}{Things-MEG} & 0.058             & 0.327             & 0.695             & 0.753             & 0.593             & 0.700             & -                 & 0.630 \\
        ATM~\cite{li2024eeggd}                           &  & 0.104             & \textbf{0.340}    & 0.613             & 0.672             & 0.619             & 0.603             & -                 & 0.651 \\
        AVDE~\cite{dai2026avde}                          &  & 0.124             & \underline{0.339} & \textbf{0.728}    & 0.801             & 0.685             & 0.720             & -                 & 0.651 \\
        \rowcolor{blue!10} \textbf{Ours~(B,I)}           &  & \underline{0.130} & 0.309             & 0.708             & \underline{0.808} & \underline{0.710} & \underline{0.762} & \textbf{0.905}    & \underline{0.605} \\
        \rowcolor{blue!10} \textbf{Ours~(B,I,T)}         &  & \textbf{0.131}    & 0.312             & \underline{0.716} & \textbf{0.820}    & \textbf{0.712}    & \textbf{0.765}    & \underline{0.906} & \textbf{0.604} \\
    \midrule
        ATM~\cite{li2024eeggd}                           & \multirow{6}{*}{Things-EEG} & 0.160             & 0.345             & 0.776             & 0.866             & 0.734             & 0.786             & -                 & 0.582 \\
        CognitionCapturer~\cite{zhang2024cognition}      &  & 0.175             & 0.366             & 0.760             & 0.610             & 0.721             & 0.744             & -                 & 0.577 \\
        ENIGMA~\cite{kneeland2026enigma}                 &  & 0.167             & \textbf{0.426}    & 0.830             & \underline{0.891} & 0.765             & 0.803             & 0.858             & 0.540 \\
        AVDE~\cite{dai2026avde}                          &  & 0.188             & \underline{0.396} & 0.817             & 0.889             & 0.765             & 0.795             & -                 & 0.557 \\
        \rowcolor{blue!10} \textbf{Ours~(B,I)}           &  & \textbf{0.233}    & 0.391             & \underline{0.835} & \textbf{0.914}    & \underline{0.793} & \underline{0.839} & \underline{0.843} & \underline{0.539} \\
        \rowcolor{blue!10} \textbf{Ours~(B,I,T)}         &  & \underline{0.232} & 0.389             & \textbf{0.836}    & \textbf{0.914}    & \textbf{0.816}    & \textbf{0.847}    & \textbf{0.842}    & \textbf{0.532} \\
\bottomrule
\end{tabular}
\end{adjustbox}

\end{table*}

At inference time, the visibility and target masks are specified according to the available inputs and requested outputs.
The masks select exactly one condition stream and one target stream; the third modality is masked.
The condition feature is kept clean, and the target feature is initialized from Gaussian noise.
When EEG is the condition, its aligned feature is projected into the MM-DiT joint image-text space; when image or text is the condition, the corresponding feature is used directly.
The MM-DiT iteratively updates the noisy target while keeping the condition fixed.
We apply classifier-free guidance with scale \(\eta\), using \(\hat{\epsilon}=\hat{\epsilon}_{\mathrm{uncond}}+\eta(\hat{\epsilon}_{\mathrm{cond}}-\hat{\epsilon}_{\mathrm{uncond}})\), where the unconditional prediction is obtained by removing the condition.

The complete Stage II configuration is listed in Appendix Table~\ref{tab:supp_mmdit_config}.

\subsection{Multimodal Output Decoding}

Given EEG as input, the MM-DiT generates image features or text features according to the current task within its joint image-text space.
For image reconstruction, the predicted image feature is injected via IP-Adapter~\cite{ye2023ipadapter} into a frozen SDXL-Turbo generator~\cite{sauer2023adversarial} as a visual condition.
Unlike standard diffusion generation, which starts from Gaussian noise, SDXL-Turbo is initialized with a subject-specific latent predicted from EEG by a Ridge regressor; implementation details are provided in Appendix~\ref{sec:supp_initial_latent}.
For EEG captioning, a trainable soft-prefix projector maps the text feature predicted by the MM-DiT into soft prefix tokens that condition a frozen Qwen2.5-VL-7B vision-language model~\cite{qwen2025qwen25vl}, and its training details are provided in Appendix~\ref{sec:supp_caption_adapter}.
By reversing the observed and target streams, image or text conditions can reconstruct feature-level EEG.
The reconstructed EEG features can then be used to retrieve the real EEG responses with the most similar embeddings.

\section{Experiments}

\subsection{Experimental Setup}

\paragraph{Dataset Overview.}
We evaluate both tasks on THINGS-EEG~\cite{gifford2022large}, which contains EEG recordings from 10 subjects collected under a rapid serial visual presentation paradigm.
The training set consists of 1,654 object concepts, each associated with 10 images presented four times, yielding a total of 66,160 EEG trials.
The test set includes 200 unseen concepts, each represented by a single image repeated 80 times, resulting in 16,000 EEG trials for zero-shot evaluation.
To mitigate habituation effects, both training and test images are presented in a pseudorandom order.
Each image is displayed for 100 ms and followed by a 100 ms blank screen to reduce blink-related artifacts.
EEG signals were recorded from 63 channels at a sampling rate of 1,000 Hz.
In addition, we use a large language model to generate a detailed natural-language description for each image.

\begin{table*}[!t]
\centering
\caption{Quantitative comparison of EEG captioning on THINGS-EEG. Results are obtained on subject sub-08, and reference captions are generated by a large language model. Bold and underlined values denote the best and second-best results, respectively, for each metric.}
\label{tab:eeg2text}

\begin{adjustbox}{max width=\textwidth}
\begin{tabular}{lcccccccccc}
    \toprule
        Method & BLEU1\(\uparrow\) & BLEU2\(\uparrow\) & BLEU3\(\uparrow\) & BLEU4\(\uparrow\) & METEOR\(\uparrow\) & ROUGE\(\uparrow\) & CIDEr\(\uparrow\) & SPICE\(\uparrow\) & CLIP-S\(\uparrow\) & RefCLIP-S\(\uparrow\)  \\
    \midrule
        Shikra-w~/img~\cite{chen2023shikra}       & 82.38 & 69.90 & 58.63 & 49.66 & 35.60 & 65.49 & 161.43 & 27.62 & 80.60 & 85.92 \\
    \midrule
        BrainCap~/fmri~\cite{ferrante2023brain}   & 55.96 & 36.21 & 22.70 & 14.51 & 16.68 & 40.69 & 41.30  & 9.06  & 64.31 & 69.90 \\
        UMBRAE~/fmri~\cite{xia2024umbrae}         & 59.44 & 40.48 & 27.66 & 19.03 & 19.45 & 43.71 & 61.06  & 12.79 & 67.78 & 73.54 \\
    \midrule
        ATM~/EEG~\cite{li2024eeggd}                   & 24.08&10.03&4.69& 2.49 & 8.50 & 22.97&12.55&3.72& 46.85&48.14  \\
        RealMind~/EEG~\cite{li2025realmind}           & 26.59&-&-& 4.31 & \textbf{17.79} & 17.76&-&-& \textbf{55.78}&- \\
        ENIGMA~/EEG~\cite{kneeland2026enigma}         & 25.57             &\underline{11.90}&5.82              & 3.02              & 9.48              & 25.16&12.65&3.93& 48.41&49.00 \\
        AVDE~/EEG~\cite{dai2026avde}                  & 25.46             &11.63            &5.39              & 2.70              & 9.23              & 24.48&13.65&3.48& 49.51&49.90 \\
        \rowcolor{blue!10} \textbf{Ours(B,T)~/EEG}    & \textbf{32.29}    & \textbf{17.54}  & \underline{9.89} & \underline{6.11}  & 11.93             & \underline{29.79} & \underline{28.76}  & \underline{5.43}        & 50.20             & \underline{52.15} \\
        \rowcolor{blue!10} \textbf{Ours(B,I,T)~/EEG}  & \underline{31.91} & \textbf{17.54}  & \textbf{10.21}   & \textbf{6.35}     & \underline{12.32} & \textbf{30.16}    & \textbf{30.32}     & \textbf{6.51}           & \underline{51.22} & \textbf{52.73} \\
    \bottomrule
\end{tabular}
\end{adjustbox}

\end{table*}

\paragraph{Data Preprocessing.}
The EEG data are band-pass filtered between 0.1 and 100 Hz.
The continuous signals are segmented into trials from 0 to 1,000 ms after stimulus onset, and baseline correction is performed using the mean of the 200 ms pre-stimulus data.
All retained channels are downsampled to 250 Hz, and multivariate noise normalization is applied to the training data.
To improve the signal-to-noise ratio, repeated EEG trials from the same image in the test set are averaged, while each training trial is retained separately.

\subsection{EEG Image Reconstruction}

For image reconstruction, we compare EMDiT with Benchetrit et al.~\cite{benchetrit2023brain}, ATM~\cite{li2024eeggd}, AVDE~\cite{dai2026avde}, CognitionCapturer~\cite{zhang2024cognition}, and ENIGMA~\cite{kneeland2026enigma}.
Reconstruction quality is evaluated using PixCorr, SSIM, AlexNet(2), AlexNet(5), Inception, CLIP, EfficientNet-B, and SwAV.
Because magnetoencephalography (MEG) is also a non-invasive brain signal and its trial organization is similar to that of EEG, we further evaluate generalization on THINGS-MEG~\cite{hebart2023things}.
The corresponding results are reported in Table~\ref{tab:eeg2image}.
Consistent with Section~\ref{sec:method}, \(B\), \(I\), and \(T\) denote EEG, image, and text.
The labels \(B,I\), \(B,T\), and \(B,I,T\) in Tables~\ref{tab:eeg2image} and~\ref{tab:eeg2text} denote MM-DiT joint-modeling configurations.
\(B,I\) is trained only on the bidirectional EEG-image mapping, while \(B,T\) is trained only on the bidirectional EEG-text mapping; both serve as single-space controls.
\(B,I,T\) is trained on all three bidirectional mappings and therefore corresponds to the joint image-text space.

For reconstruction, we compare \(B,I\) with \(B,I,T\) to test whether adding the text stream improves image reconstruction.

EMDiT achieves state-of-the-art reconstruction performance on THINGS-EEG and THINGS-MEG.
Compared with the image-only configuration \(B,I\), the joint configuration \(B,I,T\) improves the high-level semantic metrics, indicating that the text stream in the joint image-text space provides complementary semantic supervision, yielding additional gains in EEG image reconstruction beyond image-only supervision.
Figure~\ref{fig:reconstruction_results} shows that our reconstructions are also semantically more consistent with the viewed stimuli.
More quantitative and qualitative image reconstruction results are provided in Appendices~\ref{sec:supp_eeg_recon}, \ref{sec:supp_meg_recon}, and~\ref{sec:supp_qual_image}.

\subsection{EEG Captioning}
For EEG captioning, RealMind~\cite{li2025realmind} is the only dedicated EEG captioning baseline in our comparison.
ATM~\cite{li2024eeggd}, ENIGMA~\cite{kneeland2026enigma}, and AVDE~\cite{dai2026avde} are reconstruction methods, for which captions are obtained by applying a large language model to their reconstructed images.
We also include BrainCap~\cite{ferrante2023brain} and UMBRAE~\cite{xia2024umbrae} as fMRI references and Shikra~\cite{chen2023shikra} as an image-conditioned reference.
Caption quality is evaluated using BLEU-1 through BLEU-4, METEOR, ROUGE, CIDEr, SPICE, CLIP-S, and RefCLIP-S.
The corresponding results are reported in Table~\ref{tab:eeg2text}.
For captioning, we compare \(B,T\) with \(B,I,T\) to test whether adding the image stream improves EEG caption generation.

\begin{figure}[t]
\centering
\includegraphics[width=\linewidth]{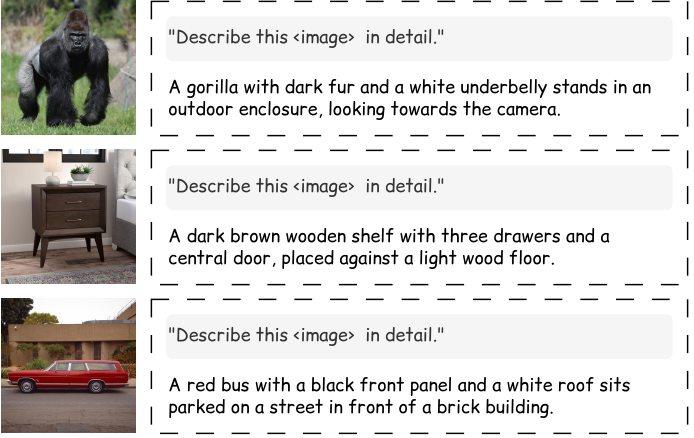}
\caption{Qualitative EEG captioning examples from our method on THINGS-EEG (subject sub-08). The figure shows the external stimuli and the corresponding captions generated by our method.}
\label{fig:captioning_results}
\end{figure}

EMDiT attains state-of-the-art performance on most captioning metrics.
Compared with \(B,T\), the joint configuration \(B,I,T\) improves the high-level semantic metrics while remaining competitive on lexical matching, suggesting that the joint image-text space allows visual information to complement language supervision and strengthens the semantic grounding of EEG-generated captions.
Figure~\ref{fig:captioning_results} presents representative qualitative results.
More quantitative and qualitative captioning results are provided in Appendices~\ref{sec:supp_eeg_caption} and~\ref{sec:supp_qual_caption}.

\subsection{Ablation Study and Analysis}
\label{sec:ablation}

\begin{table}[t]
\centering
\small
\caption{Feature-level EEG reconstruction from image and text conditions on THINGS-EEG (subject sub-08). Random controls use Gaussian noise in place of the condition feature. Bold and underlined values denote the best and second-best results, respectively.}
\label{tab:eeg_feature_reconstruction}
\setlength{\tabcolsep}{4pt}
\begin{adjustbox}{max width=\linewidth}
\begin{tabular}{lccccc}
\toprule
Condition & PCC\(\uparrow\) & MSE\(\downarrow\) & RSA\(\uparrow\) & Top-1\(\uparrow\) & Top-5\(\uparrow\) \\
\midrule
Random (I→B) & 0.032 & 0.094 & -0.004 & 0.005 & 0.027 \\
Random (T→B) & 0.032 & 0.089 & -0.003 & 0.005 & 0.025 \\
\rowcolor{blue!10} \textbf{Ours (I→B)} & \textbf{0.497} & \underline{0.081} & \textbf{0.600} & \textbf{0.425} & \textbf{0.747} \\
\rowcolor{blue!10} \textbf{Ours (T→B)} & \underline{0.453} & \textbf{0.078} & \underline{0.535} & \underline{0.313} & \underline{0.620} \\
\bottomrule
\end{tabular}
\end{adjustbox}
\end{table}

\begin{table*}[!t]
\centering
\caption{Encoder substitution and image-side projection ablation on THINGS-EEG (subject sub-08). Linear indicates whether the learnable projection after the frozen image encoder is used to construct the image-text alignment space. Bold and underlined values denote the best and second-best results, respectively, for each metric.}
\label{tab:encoder}

\begin{adjustbox}{max width=\textwidth}
    \begin{tabular}{lccccccccc}
    \toprule
        EEG Encoder & Linear & PixCorr\(\uparrow\) & SSIM\(\uparrow\) & AlexNet(2)\(\uparrow\) & AlexNet(5)\(\uparrow\) & Inception\(\uparrow\) & CLIP\(\uparrow\) & EffNet-B\(\downarrow\) & SwAV\(\downarrow\) \\
    \midrule
       LaBraM~\cite{jiang2024labram}  & \(\times\)   &0.205 &0.366 &0.794 &0.853 &0.690 &0.742 &0.900 &0.585  \\
       REVE~\cite{elouahidi2025reve}  & \(\times\)   &0.195 &0.373 &0.756 &0.837 &0.684 &0.711 &0.922 &0.610  \\
       LUNA~\cite{doner2025luna}      & \(\times\)   &0.124 &0.271 &0.640 &0.714 &0.586 &0.618 &0.967 &0.664  \\
       ATM~\cite{li2024eeggd}         & \(\times\)   & \textbf{0.237} & \underline{0.387} & \underline{0.833} & \underline{0.910} & \underline{0.795} & \underline{0.841} & \underline{0.846} & \underline{0.540}  \\
    \midrule
       LaBraM~\cite{jiang2024labram}  & $\checkmark$  &0.218 &0.374 &0.797 &0.856 &0.729 &0.754 &0.894 &0.580 \\
       REVE~\cite{elouahidi2025reve}  & $\checkmark$  &0.186 &0.373 &0.768 &0.839 &0.683 &0.721 &0.916 &0.606 \\
       LUNA~\cite{doner2025luna}      & $\checkmark$  &0.124 &0.286 &0.645 &0.708 &0.591 &0.621 &0.970 &0.664 \\
       \rowcolor{blue!10}  ATM~\cite{li2024eeggd}         & $\checkmark$ & \underline{0.232} & \textbf{0.389} & \textbf{0.836} & \textbf{0.914} & \textbf{0.816} & \textbf{0.847} & \textbf{0.842} & \textbf{0.532} \\
    \bottomrule
    \end{tabular}
\end{adjustbox}

\end{table*}

\begin{table*}[!t]
\centering
\caption{Robustness to different text sources for EEG captioning on THINGS-EEG (subject sub-08). Captions are generated from each stimulus image by a vision-language model and used as the text source for both image-text alignment and MM-DiT joint modeling. Bold and underlined values denote the best and second-best results, respectively, for each metric.}
\label{tab:textsource}

\begin{adjustbox}{max width=\textwidth}
    \begin{tabular}{lcccccccccc}
    \toprule
        Text-Source & BLEU1\(\uparrow\) & BLEU2\(\uparrow\) & BLEU3\(\uparrow\) & BLEU4\(\uparrow\) & METEOR\(\uparrow\) & ROUGE\(\uparrow\) & CIDEr\(\uparrow\) & SPICE\(\uparrow\) & CLIP-S\(\uparrow\) & RefCLIP-S\(\uparrow\)  \\
    \midrule
       Qwen2.5-VL~\cite{qwen2025qwen25vl}    &\underline{31.91} &\underline{17.54} &10.21 &6.35 &\underline{12.32} &\underline{30.16} &\underline{30.32} &\underline{6.51} &\textbf{51.22} &52.73 \\
       LLaVA~\cite{liu2023visual}            &30.57 &15.39 &7.39  &3.84 &10.41 &29.60 &26.87 &3.71 &50.71 &\underline{53.56} \\
       InternVL~\cite{chen2024internvl}      &\textbf{35.57} &\textbf{20.53} &\underline{11.56} &\underline{7.02} &\textbf{13.22} &\textbf{33.59} &30.11 &6.25 &50.74 &52.74 \\
       Florence-2~\cite{xiao2024florence2}   &31.43 &18.55 &\textbf{12.15} &\textbf{8.20} &10.44 &29.19 &\textbf{36.70} &\textbf{8.24} &\underline{51.14} &\textbf{55.62} \\
    \bottomrule
    \end{tabular}
\end{adjustbox}

\end{table*}

Having established the effectiveness of the joint image-text space for EEG image reconstruction and captioning, we next analyze the reverse EEG reconstruction direction and two upstream components: feature extraction and textual supervision.
We further report robustness to token counts across the EEG, image, and text streams, an ablation on the semantic regularization term, and a separately trained variant for joint image-text generation in Appendices~\ref{sec:supp_token_number_robustness}, \ref{sec:supp_semantic_regularization_ablation}, and~\ref{sec:supp_joint_generation}, respectively.

\paragraph{Reverse EEG Feature Reconstruction.}
To test whether the same backbone supports prediction toward EEG, we condition the MM-DiT on image or text features and reconstruct the corresponding EEG feature.
As controls, we replace the condition with random Gaussian features while keeping the remaining pipeline unchanged.
We report Pearson correlation (PCC), mean squared error (MSE), representational similarity analysis (RSA), and Top-1/Top-5 retrieval of the matching EEG response.
Table~\ref{tab:eeg_feature_reconstruction} reports the results.

Both conditional variants substantially outperform the random controls, showing that the reconstructed EEG features retain stimulus-related information.
Image conditions obtain higher PCC, RSA, Top-1, and Top-5, whereas text conditions obtain a slightly lower MSE.
These results verify the reverse conditional path of the unified backbone and support using the reconstructed EEG features for response retrieval.

\paragraph{Encoder and Projection Ablation.}

For feature extraction, we perform an encoder substitution study and an image-side projection ablation.
For encoder substitution, we replace ATM with REVE, LUNA, and LaBraM, while keeping the frozen image and text encoders, MM-DiT, training schedule, and evaluation protocol unchanged.
For the projection ablation, each encoder is evaluated with and without the learnable projection after the frozen image encoder.
This projection constructs the image-text alignment space and maps EEG into it, while the MM-DiT and its joint image-text space remain unchanged in all rows.
Table~\ref{tab:encoder} reports the corresponding image reconstruction results.
ATM with the projection achieves the strongest overall reconstruction, particularly on high-level metrics, and is therefore adopted as the default EEG encoder.
Replacing ATM with the other EEG encoders reduces high-level reconstruction performance, showing that the choice of EEG encoder has a clear effect on downstream reconstruction.
Regarding the image-side projection, it improves most high-level metrics for ATM, REVE, and LaBraM, while the changes in pixel-level metrics are mixed.
LUNA performs substantially worse overall and does not benefit uniformly across metrics.
We therefore use ATM with the image-side projection in the final model.

\paragraph{Robustness to Text Sources.}
To assess the dependence on textual supervision, we generate one caption per image with Qwen2.5-VL, LLaVA, InternVL, or Florence-2.
Each caption set is used both to train the corresponding image-text alignment space and as the text stream for MM-DiT joint modeling, while all other settings remain identical.
Table~\ref{tab:textsource} reports the captioning results.
Although the metrics vary with the style and granularity of the generated captions, all four sources support effective caption decoding and no single source dominates every metric.
These results indicate that EMDiT is robust to the choice of text source rather than depending on a specific caption generator.

\section{Discussion}

\paragraph{Conclusion.}
In this work, we proposed EMDiT, a unified framework for EEG image reconstruction and captioning in one backbone.
Its multi-stream MM-DiT couples aligned EEG, image, and text tokens through cross-modal attention, forming a joint image-text space that lets text supervision improve semantic reconstruction and image information ground caption generation.
On THINGS-EEG, EMDiT achieves state-of-the-art performance on both tasks, surpassing dedicated single-task models.
Controlled ablations confirm the benefit of joint over single-modality modeling.

\paragraph{Limitations and Future Work.}
Unlike MM-DiT models that predict image latents and token-level text sequences, EMDiT predicts compact image and text embeddings followed by pretrained decoders.
This matches the limited volume and signal quality of current EEG data, but constrains fine-grained visual and linguistic detail.
As EEG datasets grow in scale and quality, richer latent or token-level outputs can enable higher-fidelity reconstruction and more expressive captions.

\section*{LLM Usage Statement}
We used ChatGPT to refine author-prepared manuscript text, related-work discussions, implementation code, and materials for experimental design, execution, and analysis. Qwen2.5-VL~\cite{qwen2025qwen25vl}, LLaVA~\cite{liu2023visual}, InternVL~\cite{chen2024internvl}, and Florence-2~\cite{xiao2024florence2} were used to generate natural-language descriptions for the images in THINGS-EEG~\cite{gifford2022large} and THINGS-MEG~\cite{hebart2023things}. These descriptions served as textual supervision for the image-text alignment space and MM-DiT joint modeling. We also shared the full manuscript with OpenAI (ChatGPT/GPT) to obtain reviewer-style feedback. The authors developed the research ideas, hypotheses, claims, and conclusions without LLM or generative AI assistance. The authors take full responsibility for all submitted content.

{
    \small
    \bibliographystyle{ieeenat_fullname}
    \bibliography{main}
}

\clearpage
\setcounter{page}{1}
\onecolumn
\raggedbottom

\begin{center}
{\Large\bfseries \thetitle}\\[0.5em]
{\large Supplementary Material}
\end{center}

\vspace{1em}

\appendix

\setcounter{figure}{0}
\setcounter{table}{0}
\setcounter{equation}{0}
\renewcommand{\thefigure}{S\arabic{figure}}
\renewcommand{\thetable}{S\arabic{table}}
\renewcommand{\theequation}{S\arabic{equation}}

\section*{Overview}
This supplementary material provides implementation details, additional analyses, and complete experimental and qualitative results for EMDiT.
\begin{itemize}
  \item \textbf{A. Model Configuration and Ablation Studies.} We describe the Stage I configuration for image-text-aligned EEG representation learning, including the image-side linear layer and subject-specific ATM training, and the Stage II MM-DiT configuration. We further analyze robustness to token counts and conduct an ablation study on semantic regularization.
  \item \textbf{B. Decoding-Stage Details.} We present the subject-specific latent predictor for initializing image reconstruction and the soft-prefix adapter that converts predicted text features into captions with a frozen language model.
  \item \textbf{C. Additional Experimental Results.} We report subject-level image reconstruction results on THINGS-EEG and THINGS-MEG, subject-level EEG captioning results on THINGS-EEG, and a model variant capable of joint image-text generation.
  \item \textbf{D. Additional Qualitative Results.} We provide best, median, and worst reconstruction and captioning examples for all ten THINGS-EEG subjects to demonstrate model performance across different visual stimuli and subjects.
\end{itemize}

\section{Model Configuration and Ablation Studies}
\label{sec:supp_parameters}

\subsection{EEG Encoder}

Table~\ref{tab:supp_encoder_config} summarizes the Stage I architecture and training protocol used to construct the image-text alignment space.

\begin{table}[H]
\centering
\footnotesize
\caption{Stage I configuration for EEG encoder training and image-text alignment.}
\label{tab:supp_encoder_config}
\begin{tabularx}{\textwidth}{@{}lX@{}}
\toprule
Component & Configuration \\
\midrule
\multicolumn{2}{@{}l}{\textbf{Image-side linear projection}} \\
Input & Frozen CLIP ViT-H/14 image features of dimension 1024, L2-normalized before projection. \\
Architecture & The normalized input is passed through a residual MLP and is also retained as the identity branch. The MLP consists of LayerNorm, a \(1024\!\to\!1024\) linear layer, GELU, dropout 0.1, and a second \(1024\!\to\!1024\) linear layer with zero-initialized weights and bias. The MLP output is added to the same normalized input, and the resulting feature is L2-normalized to produce the final projected image feature. \\
Text supervision & The frozen CLIP text encoder extracts features from Qwen-generated object captions to supervise the image-side linear projection. \\
Objective & Symmetric CLIP contrastive loss between projected image features and the corresponding CLIP text features. \\
Optimization & Learning rate \(8\times10^{-4}\) with one optimizer step per training batch. \\
\midrule
\multicolumn{2}{@{}l}{\textbf{ATM EEG encoder (ATMS implementation)}} \\
Input & 63 EEG channels \(\times\) 250 time samples; repeated trials are averaged. \\
iTransformer & One encoder layer; model width 250; four attention heads; feed-forward width 256; GELU activation; dropout 0.25. \\
CNN head & 40 temporal filters of size \(1\times25\); average pooling with kernel \(1\times51\) and stride 5; 40 spatial filters; dropout 0.5. \\
EEG projection & Linear \(1440\!\to\!1024\), residual \(1024\!\to\!1024\) MLP, and LayerNorm. \\
Training target & Projected image features in the aligned 1024-dimensional image-text space. \\
Objective & Weighted MSE and CLIP contrastive losses with weights \(0.9\) and \(0.1\), respectively. \\
Optimization & Learning rate \(3\times10^{-4}\). \\
\midrule
\multicolumn{2}{@{}l}{\textbf{Stage I training protocol}} \\
Subject-specific pipeline & Stage I is performed separately for each of the ten subjects. Each subject-specific pipeline contains one image-side linear projection and one ATM EEG encoder. \\
Projection--encoder relationship & At each training step, the image-side linear projection is updated using the image-text CLIP loss. Its normalized output is then treated as a fixed target when updating the corresponding ATM encoder, so no gradient from the EEG loss is propagated back to the projection. \\
Frozen encoders & CLIP ViT-H/14 image encoder and CLIP text encoder. \\
Data split & Within each subject's data, a stratified class-wise split is used: for each of the 1,654 condition classes, nine of its ten images are used for training and the remaining image is held out for validation (90\%/10\%), with no overlap between the two subsets. \\
Schedule & 100 epochs with early-stopping patience 50. \\
\bottomrule
\end{tabularx}
\end{table}

\subsection{MM-DiT}

\paragraph{Parameter Configuration.}
The Stage II configuration is summarized in Table~\ref{tab:supp_mmdit_config}.

\begin{table}[H]
\centering
\footnotesize
\caption{Stage II configuration for the MM-DiT.}
\label{tab:supp_mmdit_config}
\begin{tabularx}{\textwidth}{@{}lX@{}}
\toprule
Component & Configuration \\
\midrule
\multicolumn{2}{@{}l}{\textbf{Data and features}} \\
Training scope & In contrast to the subject-specific Stage I pipelines, one shared Stage II MM-DiT is trained jointly on all ten subjects. \\
Subject conditioning & A learnable subject embedding is added to the EEG token stream to distinguish subjects. \\
Data split & The 1,654 ten-image condition classes are divided without overlap into 90\% training classes and 10\% validation classes. The same class-level split is used for all ten subjects, so their training and validation classes are identical. Validation can be performed on any subject and defaults to sub-08. \\
Feature sources & ATM EEG embeddings, frozen CLIP ViT-H/14 image features, and CLIP text features extracted from Qwen-generated object captions, each with 1024 dimensions. \\
\midrule
\multicolumn{2}{@{}l}{\textbf{MM-DiT architecture}} \\
Token counts & EEG/image/text \(=16/8/16\). \\
Transformer & Token width 256; time-embedding width 256; 16 blocks; eight heads; MLP ratio 4.0; modality-specific QKV, MLP, and AdaLN parameters. \\
Regularization & Dropout 0.1 and condition-dropout 0.1. \\
\midrule
\multicolumn{2}{@{}l}{\textbf{Training tasks and diffusion}} \\
Directed tasks & \(B\!\leftrightarrow\!I\), \(B\!\leftrightarrow\!T\), and \(I\!\leftrightarrow\!T\), giving six equally weighted tasks. \\
Diffusion process & 1,000 DDPM timesteps with a linear \(\beta\) schedule from \(10^{-4}\) to \(0.02\). \\
Noise objective & MSE normalized by the target-feature scale. \\
\midrule
\multicolumn{2}{@{}l}{\textbf{Loss terms}} \\
Semantic regularization & Semantic-loss weight 0.5; enabled when \(\bar{\alpha}_t\geq0.1\). \\
Contrastive term & Relative InfoNCE weight 0.2 with temperature 0.07. \\
\midrule
\multicolumn{2}{@{}l}{\textbf{Optimization}} \\
Optimizer & AdamW with learning rate \(10^{-4}\) and weight decay 0.01. \\
Training schedule & 60 epochs; OneCycleLR with 1,000 warmup steps. \\
\bottomrule
\end{tabularx}
\end{table}

\subsubsection{Robustness to Token Counts}
\label{sec:supp_token_number_robustness}

We evaluate robustness to the token counts of the EEG, image, and text streams by changing one stream at a time while keeping the other two fixed.
Let \(c=(N_{\mathrm{EEG}},N_{\mathrm{image}},N_{\mathrm{text}})\) denote a token configuration and let \(c_0=(16,8,16)\) be the baseline configuration.
Let \(\mathcal{T}=\{6,8,10,12,14,16,18,20\}\) denote the evaluated token counts.
The three sweeps are defined as follows:
\begin{itemize}
  \item EEG sweep: \(N_{\mathrm{image}}=8\), \(N_{\mathrm{text}}=16\), and \(N_{\mathrm{EEG}}\in\mathcal{T}\);
  \item image sweep: \(N_{\mathrm{EEG}}=16\), \(N_{\mathrm{text}}=16\), and \(N_{\mathrm{image}}\in\mathcal{T}\);
  \item text sweep: \(N_{\mathrm{EEG}}=16\), \(N_{\mathrm{image}}=8\), and \(N_{\mathrm{text}}\in\mathcal{T}\).
\end{itemize}

We evaluate each configuration using image-reconstruction metrics and captioning metrics.
These two metric groups contain eight and ten metrics, respectively.
Because these metrics have different scales and optimization directions, we convert each metric-level change into a direction-corrected relative gain and then average over all 18 metrics.
For a configuration \(c\), we compute
\begin{equation}
S(c)=\frac{1}{18}\sum_{m=1}^{18}d_m
\frac{v_m(c)-v_m(c_0)}{v_m(c_0)},
\label{eq:supp_token_score}
\end{equation}
where \(v_m(c)\) denotes metric \(m\) for configuration \(c\), \(v_m(c_0)\) is its baseline value, and \(d_m=-1\) for EfficientNet-B and SwAV because lower values are better, while \(d_m=1\) for all remaining metrics.
Therefore, a positive \(S(c)\) indicates an average improvement over \(c_0\), and a negative value indicates degradation.

\begin{figure}[H]
\centering
\includegraphics[width=0.5\textwidth]{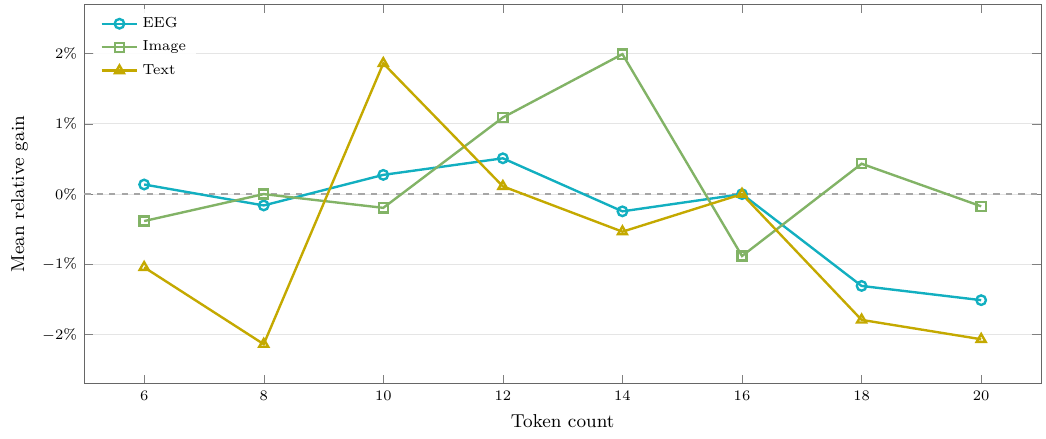}
\caption{Robustness of EMDiT to token-count changes on THINGS-EEG (subject sub-08). Curves show how performance varies with token count in the EEG, image, and text sweeps. For each curve, only the token count of the named stream changes, while the other two remain fixed as described above.}
\label{fig:supp_token_number_robustness}
\end{figure}

Across all tested configurations, the mean relative gain remains between \(-2.14\%\) and \(+1.99\%\).
This limited variation indicates that EMDiT is robust to token-count changes.
We retain \(c_0=16/8/16\) as the default configuration.

\subsubsection{Semantic Regularization Ablation}
\label{sec:supp_semantic_regularization_ablation}

Using the same notation as the main text, we consider the semantic regularizer \(\lambda_t\ell_m^{\mathrm{sem}}\), where \(\lambda_t=\lambda_{\mathrm{sem}}\mathbf{1}[\bar{\alpha}_t\ge\tau]\).
We compare removing this term (\(\lambda_{\mathrm{sem}}=0\)) with the main setting (\(\lambda_{\mathrm{sem}}=0.5\)), while keeping all other settings unchanged.

Table~\ref{tab:supp_semantic_reg_ablation} reports the corresponding image reconstruction and EEG captioning results.

\begin{table}[H]
\centering
\caption{Semantic regularization ablation on THINGS-EEG (subject sub-08). The first row removes semantic regularization and the second uses the main setting. The top block reports image reconstruction and the bottom block reports EEG captioning. Bold values denote the best result for each metric.}
\label{tab:supp_semantic_reg_ablation}

\scriptsize
\begin{adjustbox}{max width=\textwidth}
\begin{tabular}{cccccccccccc}
\toprule
\multicolumn{12}{c}{\textbf{EEG Image Reconstruction}} \\
\cmidrule(lr){1-12}
\multirow{2}{*}{Method} & \multirow{2}{*}{Semantic Reg.}
& \multicolumn{4}{c}{Low-Level}
& \multicolumn{6}{c}{High-Level} \\
\cmidrule(lr){3-6}
\cmidrule(lr){7-12}
& & \multicolumn{2}{c}{PixCorr\(\uparrow\)} & \multicolumn{2}{c}{SSIM\(\uparrow\)}
& AlexNet(2)\(\uparrow\) & AlexNet(5)\(\uparrow\)
& Inception\(\uparrow\) & CLIP\(\uparrow\)
& EffNet-B\(\downarrow\) & SwAV\(\downarrow\) \\
\midrule
Ours  & \(\times\) & \multicolumn{2}{c}{0.216} & \multicolumn{2}{c}{0.383} & 0.786 & 0.867 & 0.768 & 0.822 & 0.882 & 0.544 \\
\rowcolor{blue!10} Ours  & \(\checkmark\) & \multicolumn{2}{c}{\textbf{0.232}} & \multicolumn{2}{c}{\textbf{0.389}} & \textbf{0.836} & \textbf{0.914} & \textbf{0.816} & \textbf{0.847} & \textbf{0.842} & \textbf{0.532} \\
\midrule
\multicolumn{12}{c}{\textbf{EEG Captioning}} \\
\cmidrule(lr){1-12}
Method & Semantic Reg. & BLEU-1\(\uparrow\) & BLEU-2\(\uparrow\) & BLEU-3\(\uparrow\) & BLEU-4\(\uparrow\) & METEOR\(\uparrow\) & ROUGE\(\uparrow\) & CIDEr\(\uparrow\) & SPICE\(\uparrow\) & CLIP-S\(\uparrow\) & RefCLIP-S\(\uparrow\) \\
\midrule
Ours  & \(\times\) & \textbf{33.60} & \textbf{17.78} & 10.06 & 6.15 & 11.31 & 29.42 & 23.99 & 6.29 & 50.34 & 52.00 \\
\rowcolor{blue!10} Ours  & \(\checkmark\) & 31.91 & 17.54 & \textbf{10.21} & \textbf{6.35} & \textbf{12.32} & \textbf{30.16} & \textbf{30.32} & \textbf{6.51} & \textbf{51.22} & \textbf{52.73} \\
\bottomrule
\end{tabular}
\end{adjustbox}
\end{table}

Removing semantic regularization degrades all eight image-reconstruction metrics and eight of the ten captioning metrics.
This degradation in both tasks demonstrates that the semantic regularizer is necessary during training to learn an effective shared image-text space, benefiting both image reconstruction and EEG captioning.

\section{Decoding-Stage Details}
\label{sec:supp_decoding}

\subsection{Initial-Latent Prediction for Image Reconstruction}
\label{sec:supp_initial_latent}

In the image reconstruction stage, IP-Adapter injects the EEG-predicted MM-DiT image feature into SDXL-Turbo as a visual condition.
Unlike standard diffusion generation, which starts from Gaussian noise, SDXL-Turbo is initialized with a \(4\times64\times64\) initial latent predicted by a subject-specific Ridge regressor.
Noise is added to this VAE-scaled latent up to the starting timestep determined by a strength of 0.8; the resulting latent is partially denoised with a sampling scheduler configured for four inference steps.
The sampler uses a guidance scale of 0.0, and IP-Adapter is applied with a scale of 2.5.
The final denoised latent is then decoded by the frozen VAE to produce the reconstructed image.

To train this predictor, EEG trials associated with the same image are averaged, the first 20 temporal samples are discarded, and the remaining channel-time features are flattened into a vector.
The resulting feature vector is standardized using the mean and standard deviation computed exclusively from the training EEG.
During inference, test EEG feature vectors are standardized using the same training-set statistics.
For each training image, we process it at \(512\times512\) and encode it with the frozen SDXL-Turbo VAE to obtain a latent target.
For each subject, a multi-output Ridge regressor with fixed \(\alpha=0\) and an intercept maps the standardized EEG feature vector to the flattened latent target.
Let \(X\in\mathbb{R}^{N\times D_{\mathrm{EEG}}}\) denote the matrix of standardized training EEG feature vectors, \(Y\in\mathbb{R}^{N\times D_{\mathrm{lat}}}\) denote the matrix of flattened latent targets with \(D_{\mathrm{lat}}=4\times64\times64\), and \(W\in\mathbb{R}^{D_{\mathrm{EEG}}\times D_{\mathrm{lat}}}\) and \(b\in\mathbb{R}^{D_{\mathrm{lat}}}\) denote the regression weights and intercept.
The initial-latent predictor is fitted by minimizing
\begin{equation}
\mathcal{L}_{\mathrm{init}}
\ =\left\lVert XW+\mathbf{1}b^\top-Y\right\rVert_F^2
+\alpha\left\lVert W\right\rVert_F^2.
\label{eq:supp_initial_loss}
\end{equation}
The standardization statistics and Ridge regressors are fitted only on training data; no test images or target latents are used during inference.

To evaluate whether adding the initial latent is beneficial, we conduct an ablation with and without it while keeping all other settings fixed.

\begin{table}[H]
\centering
\caption{Ablation study on whether to add the initial latent for EEG image reconstruction on subject sub-08. All other settings are fixed. Bold values denote the best result for each metric.}
\label{tab:supp_initial_latent_ablation}
\small
\begin{adjustbox}{max width=\textwidth}
\begin{tabular}{cccccccccc}
\toprule
\multirow{2}{*}{Method} & \multirow{2}{*}{Initial latent}
& \multicolumn{2}{c}{Low-Level}
& \multicolumn{6}{c}{High-Level} \\
\cmidrule(lr){3-4}\cmidrule(lr){5-10}
& & PixCorr\(\uparrow\) & SSIM\(\uparrow\)
& AlexNet(2)\(\uparrow\) & AlexNet(5)\(\uparrow\)
& Inception\(\uparrow\) & CLIP\(\uparrow\)
& EffNet-B\(\downarrow\) & SwAV\(\downarrow\) \\
\midrule
Ours & \(\times\) & 0.210 & 0.377 & 0.826 & 0.907 & 0.808 & 0.846 & 0.846 & 0.536 \\
\rowcolor{blue!10} Ours & \(\checkmark\) & \textbf{0.232} & \textbf{0.389} & \textbf{0.836} & \textbf{0.914} & \textbf{0.816} & \textbf{0.847} & \textbf{0.842} & \textbf{0.532} \\
\bottomrule
\end{tabular}
\end{adjustbox}
\end{table}

Adding the predicted initial latent substantially improves the low-level metrics, increasing PixCorr from 0.210 to 0.232 and SSIM from 0.377 to 0.389, while the high-level metrics improve more modestly.
Even without the initial latent, the model still achieves strong reconstruction performance.
In this case, it relies only on the EEG-predicted MM-DiT image feature, which is injected into SDXL-Turbo through IP-Adapter, and starts generation from Gaussian noise.
Under this setting, it already achieves state-of-the-art performance among the compared methods on six of the eight reconstruction metrics: PixCorr, AlexNet(5), Inception, CLIP, EffNet-B, and SwAV.
The initial latent therefore provides a further improvement rather than being a prerequisite for strong reconstruction performance.

\subsection{Soft-Prefix Adapter Training for EEG Captioning}
\label{sec:supp_caption_adapter}

The captioning adapter maps the \(1024\)-dimensional text feature produced by the MM-DiT to \(K=8\) soft-prefix tokens for a frozen Qwen2.5-VL-7B-Instruct model.
The adapter consists of LayerNorm, a linear layer from 1024 to 2048 dimensions, a GELU activation, and a linear layer that outputs \(K\) tokens in the \(d\)-dimensional language-model embedding space.
During training, the soft prefix is concatenated with the embeddings of a fixed instruction prompt and the target caption tokens.
The fixed prompt is \texttt{Describe this \textless image\textgreater{} in detail}.
Training uses teacher forcing: target caption token embeddings are appended after the prompt, and the causal language model predicts each next target token from its preceding context.
The cross-entropy loss is computed only at target-token positions, while the Qwen parameters are frozen and only the adapter is optimized.
Let \(f_i\) denote the text feature for sample \(i\), \(P_i=R_\theta(f_i)\in\mathbb{R}^{K\times d}\) its soft prefix, \(q\) the fixed instruction prompt, and \(y_i=(y_{i,1},\ldots,y_{i,T_i})\) the target caption tokens.
The adapter parameters \(\theta\) are optimized with the autoregressive cross-entropy loss
\begin{equation}
\mathcal{L}_{\mathrm{cap}}
\ =-\frac{1}{\sum_i T_i}
\sum_i\sum_{t=1}^{T_i}
\log p_\phi\!\left(y_{i,t}\mid P_i,q,y_{i,<t}\right),
\label{eq:supp_caption_loss}
\end{equation}
where \(\phi\) denotes the frozen Qwen parameters and \(y_{i,<t}\) contains the preceding caption tokens.
The soft-prefix and instruction-prompt positions are excluded from the loss through label masking.
At inference, the EEG-predicted text feature is mapped to the soft prefix, and only this soft prefix and the fixed prompt are passed to the frozen model.
The model autoregressively generates up to 64 new tokens with greedy decoding, and the generated token sequence is detokenized into the final caption used for evaluation.
For robustness experiments with different textual supervision sources, a separate adapter is trained on the corresponding text-feature space.

\section{Additional Experimental Results}
\label{sec:supp_experimental_results}

\subsection{THINGS-EEG Image Reconstruction}
\label{sec:supp_eeg_recon}

Table~\ref{tab:supp_eeg_recon} supplements the THINGS-EEG image reconstruction table in the experimental section of the main paper.
For each subject, the two rows report results under \(B,I\) and \(B,I,T\), respectively.

\begin{table}[H]
\centering
\small
\caption{Per-subject image reconstruction results on THINGS-EEG. Bold values indicate the better result between \(B,I\) and \(B,I,T\) for each subject and for the average. The final two rows report the mean across all ten subjects.}
\label{tab:supp_eeg_recon}
\begin{adjustbox}{max width=\textwidth}
\begin{tabular}{lccccccccc}
\toprule
\multirow{2}{*}{Method} & \multirow{2}{*}{Subject}
& \multicolumn{2}{c}{Low-Level}
& \multicolumn{6}{c}{High-Level} \\
\cmidrule(lr){3-4}
\cmidrule(lr){5-10}
& & PixCorr\(\uparrow\) & SSIM\(\uparrow\)
& AlexNet(2)\(\uparrow\) & AlexNet(5)\(\uparrow\)
& Inception\(\uparrow\) & CLIP\(\uparrow\)
& EffNet-B\(\downarrow\) & SwAV\(\downarrow\) \\
\midrule
Ours \((B,I)\) & \multirow{2}{*}{sub-01} & 0.212 & \textbf{0.373} & 0.828 & 0.886 & \textbf{0.762} & 0.801 & 0.878 & 0.571 \\
Ours \((B,I,T)\) & & \textbf{0.217} & 0.366 & \textbf{0.831} & \textbf{0.891} & 0.749 & \textbf{0.802} & \textbf{0.876} & \textbf{0.566} \\
\cmidrule(lr){1-10}
Ours \((B,I)\) & \multirow{2}{*}{sub-02} & \textbf{0.170} & \textbf{0.377} & 0.808 & 0.881 & 0.741 & 0.788 & 0.886 & \textbf{0.576} \\
Ours \((B,I,T)\) & & 0.160 & 0.366 & \textbf{0.814} & \textbf{0.884} & \textbf{0.755} & \textbf{0.794} & \textbf{0.882} & 0.579  \\
\cmidrule(lr){1-10}
Ours \((B,I)\) & \multirow{2}{*}{sub-03} & 0.208 & 0.348 & 0.814 & 0.874 & 0.733 & 0.788 & 0.893 & 0.581 \\
Ours \((B,I,T)\) & & \textbf{0.221} & \textbf{0.353} & \textbf{0.817} & \textbf{0.879} & \textbf{0.751} & \textbf{0.810} & \textbf{0.877} & \textbf{0.573} \\
\cmidrule(lr){1-10}
Ours \((B,I)\) & \multirow{2}{*}{sub-04} & 0.203 & 0.357 & 0.795 & 0.885 & 0.790 & 0.807 & \textbf{0.864} & 0.560  \\
Ours \((B,I,T)\) & & \textbf{0.209} & \textbf{0.360} & \textbf{0.800} & \textbf{0.889} & \textbf{0.798} & \textbf{0.820} & \textbf{0.864} & \textbf{0.559} \\
\cmidrule(lr){1-10}
Ours \((B,I)\) & \multirow{2}{*}{sub-05} & \textbf{0.223} & \textbf{0.393} & \textbf{0.801} & 0.845 & 0.682 & 0.738 & 0.908 & 0.605 \\
Ours \((B,I,T)\) & & 0.210 & 0.389 & 0.797 & \textbf{0.857} & \textbf{0.683} & \textbf{0.740} & \textbf{0.907} & \textbf{0.601} \\
\cmidrule(lr){1-10}
Ours \((B,I)\) & \multirow{2}{*}{sub-06} & 0.228 & \textbf{0.378} & \textbf{0.823} & 0.884 & 0.730 & 0.785 & 0.885 & 0.572 \\
Ours \((B,I,T)\) & & \textbf{0.229} & 0.377 & 0.819 & \textbf{0.886} & \textbf{0.736} & \textbf{0.790} & \textbf{0.882} & \textbf{0.569} \\
\cmidrule(lr){1-10}
Ours \((B,I)\) & \multirow{2}{*}{sub-07} & \textbf{0.206} & \textbf{0.378} & 0.803 & 0.872 & 0.759 & \textbf{0.807} & 0.862 & 0.563 \\
Ours \((B,I,T)\) & & 0.203 & 0.372 & \textbf{0.816} & \textbf{0.875} & \textbf{0.762} & 0.803 & \textbf{0.860} & \textbf{0.560}  \\
\cmidrule(lr){1-10}
Ours \((B,I)\) & \multirow{2}{*}{sub-08} & \textbf{0.233} & \textbf{0.391} & 0.835 & \textbf{0.914} & 0.793 & 0.839 & 0.843 & 0.539 \\
Ours \((B,I,T)\) & & 0.232 & 0.389 & \textbf{0.836} & \textbf{0.914} & \textbf{0.816} & \textbf{0.847} & \textbf{0.842} & \textbf{0.532} \\
\cmidrule(lr){1-10}
Ours \((B,I)\) & \multirow{2}{*}{sub-09} & 0.201 & 0.384 & 0.806 & 0.873 & \textbf{0.758} & \textbf{0.794} & 0.879 & \textbf{0.555} \\
Ours \((B,I,T)\) & & \textbf{0.214} & \textbf{0.385} & \textbf{0.818} & \textbf{0.882} & \textbf{0.758} & \textbf{0.794} & \textbf{0.878} & 0.558 \\
\cmidrule(lr){1-10}
Ours \((B,I)\) & \multirow{2}{*}{sub-10} & \textbf{0.236} & \textbf{0.410} & 0.819 & \textbf{0.894} & 0.753 & 0.801 & 0.871 & \textbf{0.557}  \\
Ours \((B,I,T)\) & & 0.226 & 0.406 & \textbf{0.821} & 0.889 & \textbf{0.759} & \textbf{0.807} & \textbf{0.869} & 0.558 \\
\midrule
Ours \((B,I)\) & \multirow{2}{*}{Average} & \textbf{0.212} & \textbf{0.379} & 0.813 & 0.881 & 0.750 & 0.795 & 0.877 & 0.568 \\
Ours \((B,I,T)\) & & \textbf{0.212} & 0.376 & \textbf{0.817} & \textbf{0.885} & \textbf{0.757} & \textbf{0.801} & \textbf{0.874} & \textbf{0.566} \\
\bottomrule
\end{tabular}
\end{adjustbox}
\end{table}

On average, \(B,I,T\) improves AlexNet(2), AlexNet(5), Inception, CLIP, EffNet-B, and SwAV over \(B,I\), while PixCorr remains unchanged and SSIM changes only slightly in the opposite direction.
This pattern indicates that the text stream in the joint image-text space mainly supplies complementary semantic supervision, improving high-level semantic consistency beyond the single image space without materially changing pixel-level reconstruction.

\subsection{THINGS-MEG Image Reconstruction}
\label{sec:supp_meg_recon}

Table~\ref{tab:supp_meg_recon} supplements the THINGS-MEG image reconstruction table in the experimental section of the main paper.
For each subject, the two rows report results under \(B,I\) and \(B,I,T\), respectively.

\begin{table}[H]
\centering
\small
\caption{Per-subject image reconstruction results on THINGS-MEG. Bold values indicate the better result between \(B,I\) and \(B,I,T\) for each subject and for the average. The final two rows report the mean across all four subjects.}
\label{tab:supp_meg_recon}
\begin{adjustbox}{max width=\textwidth}
\begin{tabular}{lccccccccc}
\toprule
\multirow{2}{*}{Method} & \multirow{2}{*}{Subject}
& \multicolumn{2}{c}{Low-Level}
& \multicolumn{6}{c}{High-Level} \\
\cmidrule(lr){3-4}
\cmidrule(lr){5-10}
& & PixCorr\(\uparrow\) & SSIM\(\uparrow\)
& AlexNet(2)\(\uparrow\) & AlexNet(5)\(\uparrow\)
& Inception\(\uparrow\) & CLIP\(\uparrow\)
& EffNet-B\(\downarrow\) & SwAV\(\downarrow\) \\
\midrule
Ours \((B,I)\) & \multirow{2}{*}{sub-01} & \textbf{0.121} & 0.281 & 0.661 & 0.779 & \textbf{0.662} & \textbf{0.731} & \textbf{0.925} & 0.622 \\
Ours \((B,I,T)\) & & 0.117 & \textbf{0.284} & \textbf{0.662} & \textbf{0.787} & 0.660 & 0.727 & 0.927 & \textbf{0.619} \\
\cmidrule(lr){1-10}
Ours \((B,I)\) & \multirow{2}{*}{sub-02} & \textbf{0.144} & 0.324 & 0.771 & 0.870 & 0.754 & \textbf{0.827} & 0.883 & 0.581 \\
Ours \((B,I,T)\) & & 0.142 & \textbf{0.332} & \textbf{0.786} & \textbf{0.886} & \textbf{0.761} & 0.822 & \textbf{0.881} & \textbf{0.576} \\
\cmidrule(lr){1-10}
Ours \((B,I)\) & \multirow{2}{*}{sub-03} & 0.123 & \textbf{0.334} & \textbf{0.742} & \textbf{0.830} & \textbf{0.732} & 0.769 & \textbf{0.893} & \textbf{0.594} \\
Ours \((B,I,T)\) & & \textbf{0.129} & 0.331 & 0.734 & 0.829 & \textbf{0.732} & \textbf{0.779} & 0.898 & 0.598 \\
\cmidrule(lr){1-10}
Ours \((B,I)\) & \multirow{2}{*}{sub-04} & 0.132 & 0.297 & 0.658 & 0.753 & 0.692 & 0.721 & 0.919 & \textbf{0.623} \\
Ours \((B,I,T)\) & & \textbf{0.136} & \textbf{0.301} & \textbf{0.682} & \textbf{0.778} & \textbf{0.695} & \textbf{0.732} & \textbf{0.918} & \textbf{0.623} \\
\midrule
Ours \((B,I)\) & \multirow{2}{*}{Average} & 0.130 & 0.309 & 0.708 & 0.808 & 0.710 & 0.762 & \textbf{0.905} & 0.605 \\
Ours \((B,I,T)\) & & \textbf{0.131} & \textbf{0.312} & \textbf{0.716} & \textbf{0.820} & \textbf{0.712} & \textbf{0.765} & 0.906 & \textbf{0.604} \\
\bottomrule
\end{tabular}
\end{adjustbox}
\end{table}

On THINGS-MEG, \(B,I,T\) improves seven of the eight averaged reconstruction metrics over the image-only \(B,I\) configuration, including both low-level metrics and five of the six high-level metrics; EffNet-B differs only marginally.
This result shows that the benefit of the joint image-text space over a single image space generalizes from EEG to MEG.

\subsection{THINGS-EEG Captioning}
\label{sec:supp_eeg_caption}

Table~\ref{tab:supp_eeg_caption} supplements the EEG captioning table in the experimental section of the main paper.
For each subject, the two rows report results under \(B,T\) and \(B,I,T\), respectively.

\begin{table}[H]
\centering
\scriptsize
\caption{Per-subject EEG captioning results on THINGS-EEG. Bold values indicate the better result between \(B,T\) and \(B,I,T\) for each subject and for the average. The final two rows report the mean across all ten subjects.}
\label{tab:supp_eeg_caption}
\begin{adjustbox}{max width=\textwidth}
\begin{tabular}{lccccccccccc}
\toprule
Method & Subject & BLEU-1\(\uparrow\) & BLEU-2\(\uparrow\)
& BLEU-3\(\uparrow\) & BLEU-4\(\uparrow\) & METEOR\(\uparrow\)
& ROUGE\(\uparrow\) & CIDEr\(\uparrow\) & SPICE\(\uparrow\)
& CLIP-S\(\uparrow\) & RefCLIP-S\(\uparrow\) \\
\midrule
Ours \((B,T)\) & \multirow{2}{*}{sub-01} & 30.20 & \textbf{15.08} & \textbf{7.50} & \textbf{4.26} & 10.90 & 27.50 & 21.93 & 4.44 & 47.90 & 49.63 \\
Ours \((B,I,T)\) & & \textbf{30.35} & 14.70 & 7.23 & 3.84 & \textbf{10.91} & \textbf{27.65} & \textbf{23.08} & \textbf{4.61} & \textbf{48.71} & \textbf{50.39} \\
\cmidrule(lr){1-12}
Ours \((B,T)\) & \multirow{2}{*}{sub-02} & \textbf{28.90} & \textbf{14.23} & \textbf{7.41} & \textbf{4.31} & 10.60 & \textbf{27.91} & 22.87 & 4.62 & 46.07 & \textbf{48.02} \\
Ours \((B,I,T)\) & & 28.78 & 13.82 & 6.98 & 3.82 & \textbf{10.61} & 27.25 & \textbf{24.29} & \textbf{4.77} & \textbf{46.22} & 47.97 \\
\cmidrule(lr){1-12}
Ours \((B,T)\) & \multirow{2}{*}{sub-03} & 29.59 & 14.75 & 7.77 & 4.38 & 11.03 & 27.86 & 22.59 & \textbf{4.59} & \textbf{47.92} & \textbf{50.00} \\
Ours \((B,I,T)\) & & \textbf{30.71} & \textbf{16.03} & \textbf{8.71} & \textbf{5.06} & \textbf{11.38} & \textbf{28.48} & \textbf{26.63} & 4.40 & 47.63 & 49.83 \\
\cmidrule(lr){1-12}
Ours \((B,T)\) & \multirow{2}{*}{sub-04} & 31.31 & 15.91 & 8.68 & 4.97 & \textbf{11.45} & \textbf{29.11} & \textbf{27.47} & \textbf{5.71} & 49.56 & 51.17 \\
Ours \((B,I,T)\) & & \textbf{31.69} & \textbf{16.16} & \textbf{8.92} & \textbf{5.23} & 11.38 & 29.00 & 26.38 & 5.35 & \textbf{50.10} & \textbf{51.66} \\
\cmidrule(lr){1-12}
Ours \((B,T)\) & \multirow{2}{*}{sub-05} & 28.14 & 13.32 & 6.41 & 3.34 & 10.11 & 25.42 & 17.74 & \textbf{4.93} & 44.82 & 46.75 \\
Ours \((B,I,T)\) & & \textbf{29.05} & \textbf{14.68} & \textbf{7.49} & \textbf{3.89} & \textbf{10.30} & \textbf{26.35} & \textbf{19.98} & 4.66 & \textbf{45.56} & \textbf{47.31} \\
\cmidrule(lr){1-12}
Ours \((B,T)\) & \multirow{2}{*}{sub-06} & 29.39 & 15.12 & 8.12 & 4.74 & \textbf{11.14} & \textbf{27.87} & 23.19 & 4.92 & 46.92 & 48.58 \\
Ours \((B,I,T)\) & & \textbf{29.76} & \textbf{15.37} & \textbf{8.35} & \textbf{4.99} & 10.96 & 27.71 & \textbf{23.28} & \textbf{5.27} & \textbf{47.80} & \textbf{49.32} \\
\cmidrule(lr){1-12}
Ours \((B,T)\) & \multirow{2}{*}{sub-07} & \textbf{31.25} & \textbf{16.11} & \textbf{8.84} & \textbf{5.34} & \textbf{11.36} & \textbf{28.57} & \textbf{25.70} & 5.63 & \textbf{48.44} & \textbf{50.00} \\
Ours \((B,I,T)\) & & 31.13 & 16.07 & 8.71 & 5.13 & 11.14 & 28.44 & 24.29 & \textbf{5.90} & 48.00 & 49.51 \\
\cmidrule(lr){1-12}
Ours \((B,T)\) & \multirow{2}{*}{sub-08} & \textbf{32.29} & \textbf{17.54} & 9.89 & 6.11 & 11.93 & 29.79 & 28.76 & 5.43 & 50.20 & 52.15 \\
Ours \((B,I,T)\) & & 31.91 & \textbf{17.54} & \textbf{10.21} & \textbf{6.35} & \textbf{12.32} & \textbf{30.16} & \textbf{30.32} & \textbf{6.51} & \textbf{51.22} & \textbf{52.73} \\
\cmidrule(lr){1-12}
Ours \((B,T)\) & \multirow{2}{*}{sub-09} & 29.58 & 14.88 & 7.49 & 4.05 & 11.15 & 28.36 & 21.02 & 4.99 & 47.31 & 49.02 \\
Ours \((B,I,T)\) & & \textbf{31.35} & \textbf{16.37} & \textbf{8.55} & \textbf{4.67} & \textbf{11.49} & \textbf{29.36} & \textbf{23.60} & \textbf{5.23} & \textbf{47.49} & \textbf{49.24} \\
\cmidrule(lr){1-12}
Ours \((B,T)\) & \multirow{2}{*}{sub-10} & 31.49 & 16.00 & 8.52 & 4.95 & 11.08 & 29.06 & 23.36 & 4.74 & 48.63 & 50.34 \\
Ours \((B,I,T)\) & & \textbf{32.05} & \textbf{16.30} & \textbf{8.98} & \textbf{5.42} & \textbf{11.37} & \textbf{29.16} & \textbf{28.53} & \textbf{4.92} & \textbf{49.22} & \textbf{50.83} \\
\midrule
Ours \((B,T)\) & \multirow{2}{*}{Average} & 30.21 & 15.29 & 8.06 & 4.65 & 11.08 & 28.15 & 23.46 & 5.00 & 47.78 & 49.57 \\
Ours \((B,I,T)\) & & \textbf{30.68} & \textbf{15.70} & \textbf{8.41} & \textbf{4.84} & \textbf{11.19} & \textbf{28.36} & \textbf{25.04} & \textbf{5.16} & \textbf{48.20} & \textbf{49.88} \\
\bottomrule
\end{tabular}
\end{adjustbox}
\end{table}

On average, \(B,I,T\) improves all ten captioning metrics over the text-only \(B,T\) configuration, with pronounced gains in CIDEr, SPICE, CLIP-S, and RefCLIP-S.
This consistent improvement shows that the image stream in the joint image-text space provides complementary visual grounding beyond the single text space, leading to captions that are more semantically complete and better aligned with the viewed stimuli.

\subsection{Joint Image-Text Generation Variant}
\label{sec:supp_joint_generation}

Joint image-text generation requires a separately trained model variant obtained by changing the training tasks to
\(B\!\to\!I\), \(I\!\to\!B\), \(B\!\to\!T\), \(T\!\to\!B\), \(B\!\to\!I\&T\), and \(I\&T\!\to\!B\),
while leaving the architecture unchanged.
At inference, this variant can simultaneously generate image and text from the same EEG input; the default model, which generates one target modality at a time, does not support this joint-output inference.

In this variant, \(B\!\to\!I\) generates an image target from EEG, \(B\!\to\!T\) generates a text target from EEG, and \(B\!\to\!I\&T\) generates image and text targets simultaneously from the same EEG input.

\begin{table}[H]
\centering
\caption{Joint image-text generation results on THINGS-EEG for subject sub-08. The top block reports image reconstruction and the bottom block reports EEG captioning. Bold values indicate the better result between the compared configurations for each metric.}
\label{tab:supp_joint_generation}

\scriptsize
\begin{adjustbox}{max width=\textwidth}
\begin{tabular}{lcccccccccc}
\toprule
\multicolumn{11}{c}{\textbf{EEG Image Reconstruction}} \\
\cmidrule(lr){1-11}
\multirow{2}{*}{Method}
& \multicolumn{4}{c}{Low-Level}
& \multicolumn{6}{c}{High-Level} \\
\cmidrule(lr){2-5}
\cmidrule(lr){6-11}
& \multicolumn{2}{c}{PixCorr\(\uparrow\)}
& \multicolumn{2}{c}{SSIM\(\uparrow\)}
& AlexNet(2)\(\uparrow\) & AlexNet(5)\(\uparrow\)
& Inception\(\uparrow\) & CLIP\(\uparrow\)
& EffNet-B\(\downarrow\) & SwAV\(\downarrow\) \\
\midrule
Ours \((B\!\to\!I)\) & \multicolumn{2}{c}{\textbf{0.227}} & \multicolumn{2}{c}{\textbf{0.394}} & \textbf{0.834} & \textbf{0.909} & 0.796 & 0.842 & 0.843 & 0.534 \\
Ours \((B\!\to\!I\,\&\,T)\) & \multicolumn{2}{c}{0.225} & \multicolumn{2}{c}{0.385} & 0.826 & 0.908 & \textbf{0.819} & \textbf{0.857} & \textbf{0.837} & \textbf{0.530} \\
\midrule
\multicolumn{11}{c}{\textbf{EEG Captioning}} \\
\cmidrule(lr){1-11}
Method & BLEU-1\(\uparrow\) & BLEU-2\(\uparrow\) & BLEU-3\(\uparrow\) & BLEU-4\(\uparrow\) & METEOR\(\uparrow\) & ROUGE\(\uparrow\) & CIDEr\(\uparrow\) & SPICE\(\uparrow\) & CLIP-S\(\uparrow\) & RefCLIP-S\(\uparrow\) \\
\midrule
Ours \((B\!\to\!T)\) & 31.81 & 17.38 & 10.09 & 6.21 & 12.21 & 30.35 & 30.43 & 5.67 & 50.54 & 52.44 \\
Ours \((B\!\to\!I\,\&\,T)\) & \textbf{33.48} & \textbf{18.63} & \textbf{10.71} & \textbf{6.69} & \textbf{12.55} & \textbf{30.71} & \textbf{34.32} & \textbf{6.53} & \textbf{51.61} & \textbf{53.52} \\
\bottomrule
\end{tabular}
\end{adjustbox}
\end{table}

\section{Additional Qualitative Results}
\label{sec:supp_qualitative_results}

\subsection{EEG Image Reconstruction}
\label{sec:supp_qual_image}

Figures~\ref{fig:supp_recon_sub01}--\ref{fig:supp_recon_sub10} show additional qualitative reconstruction examples on THINGS-EEG.
Each figure presents the best, median, and worst reconstruction results for one subject on the test set.
The examples cover a range of object categories and scene compositions and provide an overview of reconstruction quality across subjects.
It can be seen that the best examples largely preserve the semantic content of the original stimuli and generally recover the correct object category.
The median examples exhibit reasonable color and contour cues, but their semantic content remains limited.
In the worst examples, the generated images retain only a rough outline of the target scene, while object details, semantic fidelity, and overall visual quality remain poor.

\newcommand{\suppqualitativefigure}[3]{%
  \noindent\begin{minipage}[t]{\linewidth}
  \centering
  \includegraphics[width=\linewidth]{#1}
  \captionof{figure}{#2}
  \label{#3}
\end{minipage}\par\vspace{24pt}
}

\vspace{18pt}

\suppqualitativefigure{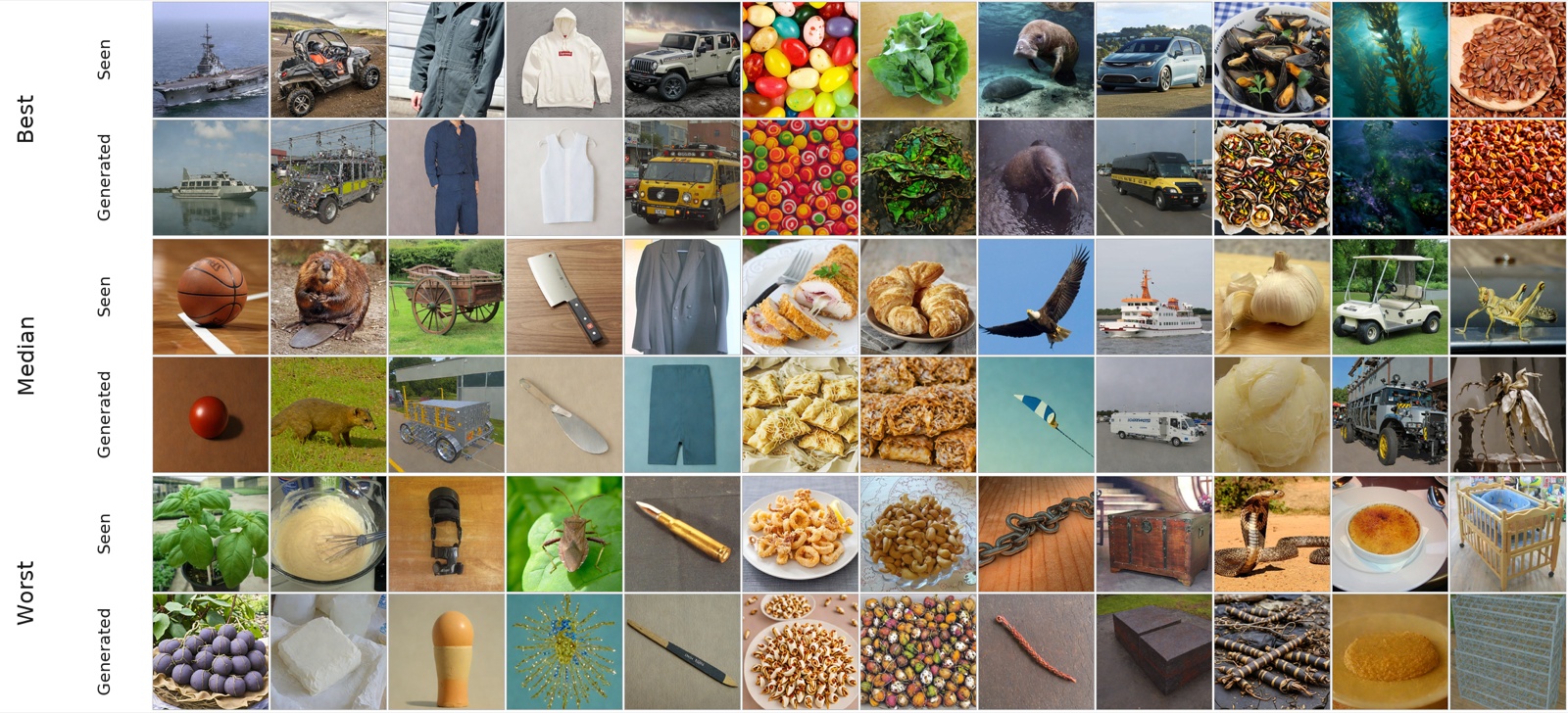}{Qualitative EEG image reconstruction results for sub-01, showing the best, median, and worst reconstruction cases.}{fig:supp_recon_sub01}
\suppqualitativefigure{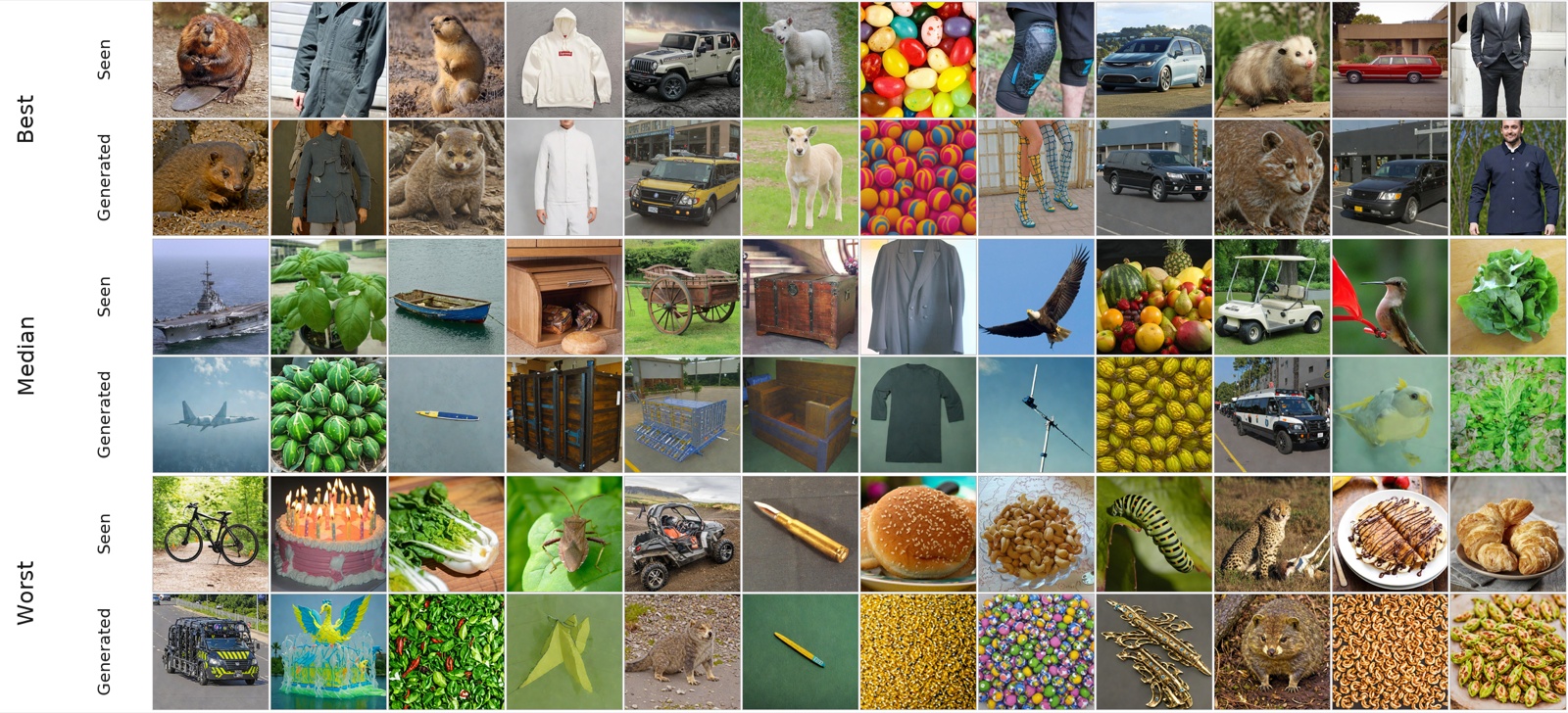}{Qualitative EEG image reconstruction results for sub-02, showing the best, median, and worst reconstruction cases.}{fig:supp_recon_sub02}
\suppqualitativefigure{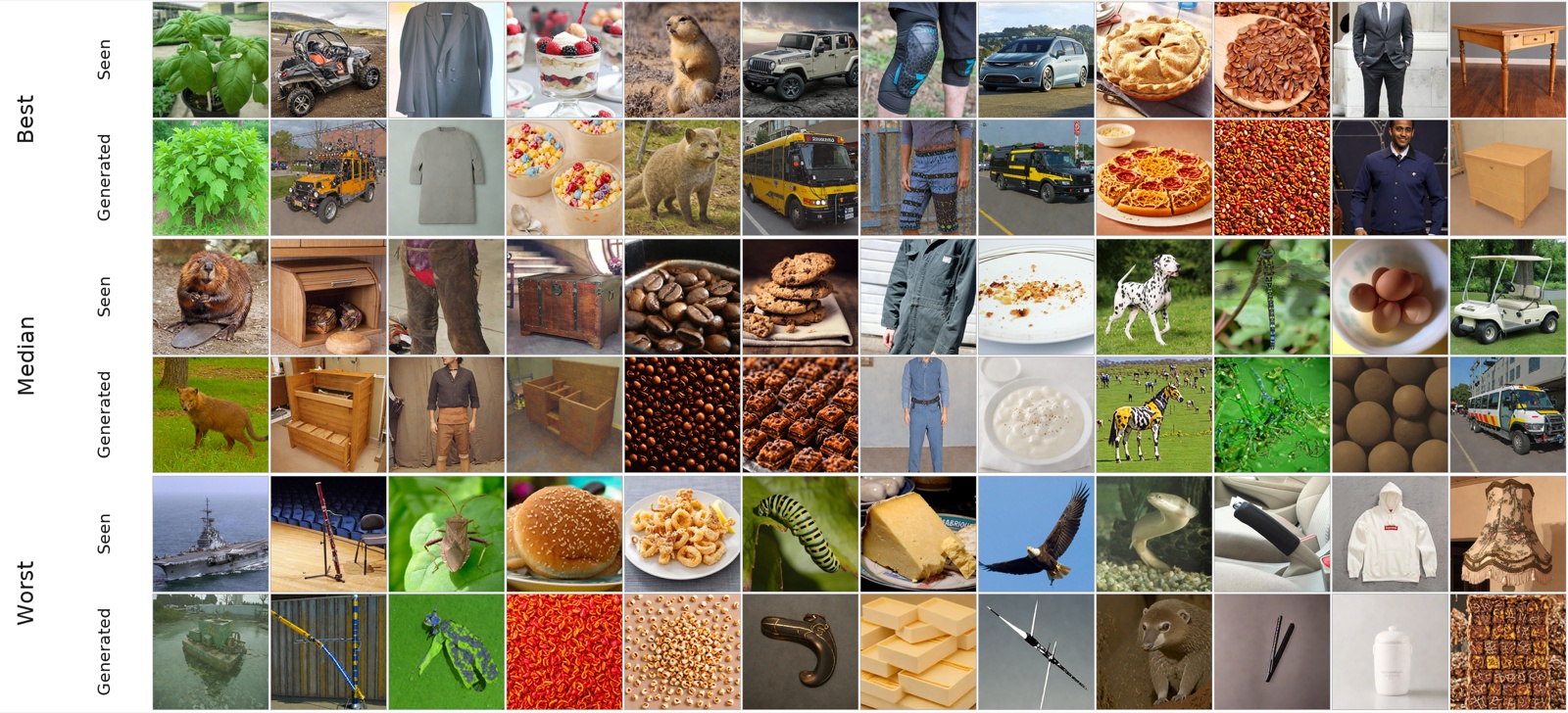}{Qualitative EEG image reconstruction results for sub-03, showing the best, median, and worst reconstruction cases.}{fig:supp_recon_sub03}
\suppqualitativefigure{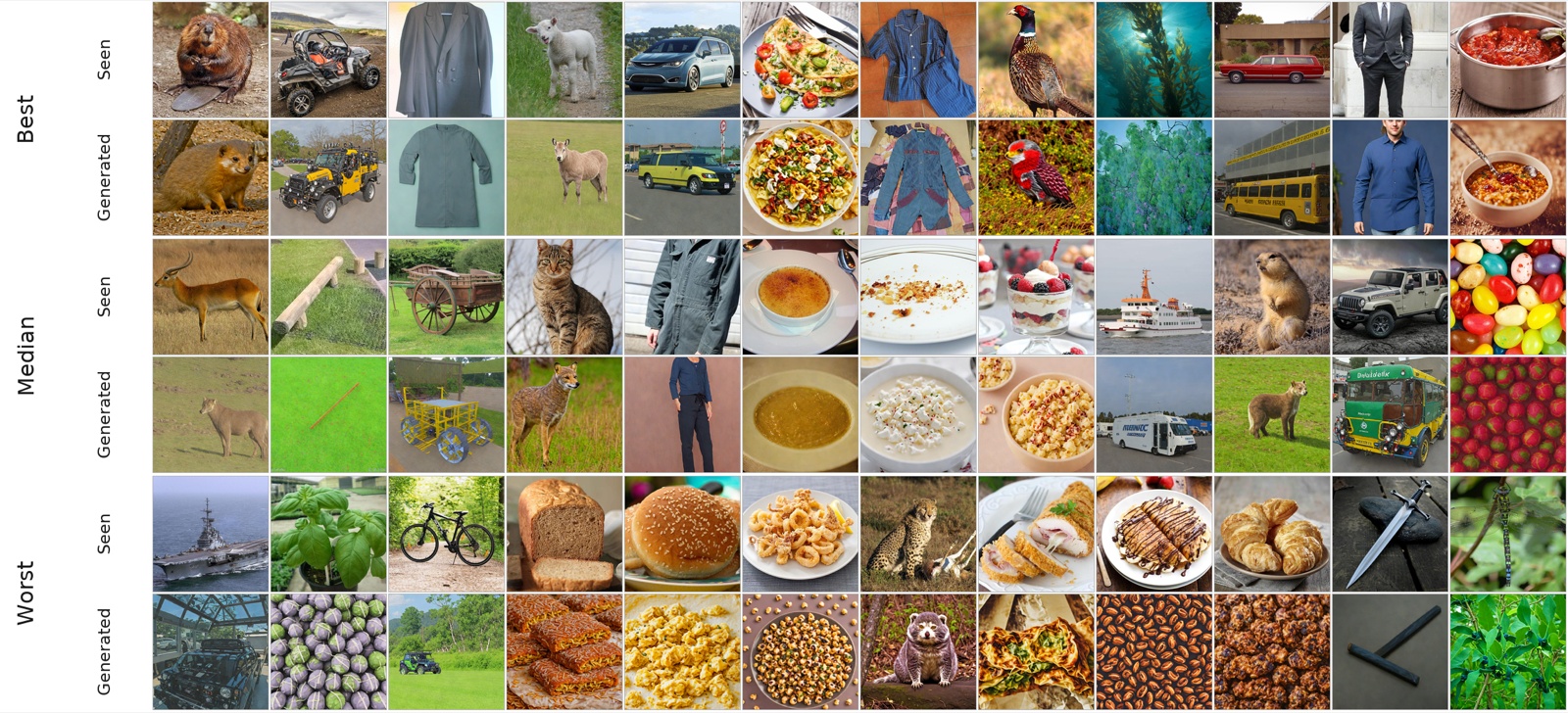}{Qualitative EEG image reconstruction results for sub-04, showing the best, median, and worst reconstruction cases.}{fig:supp_recon_sub04}
\suppqualitativefigure{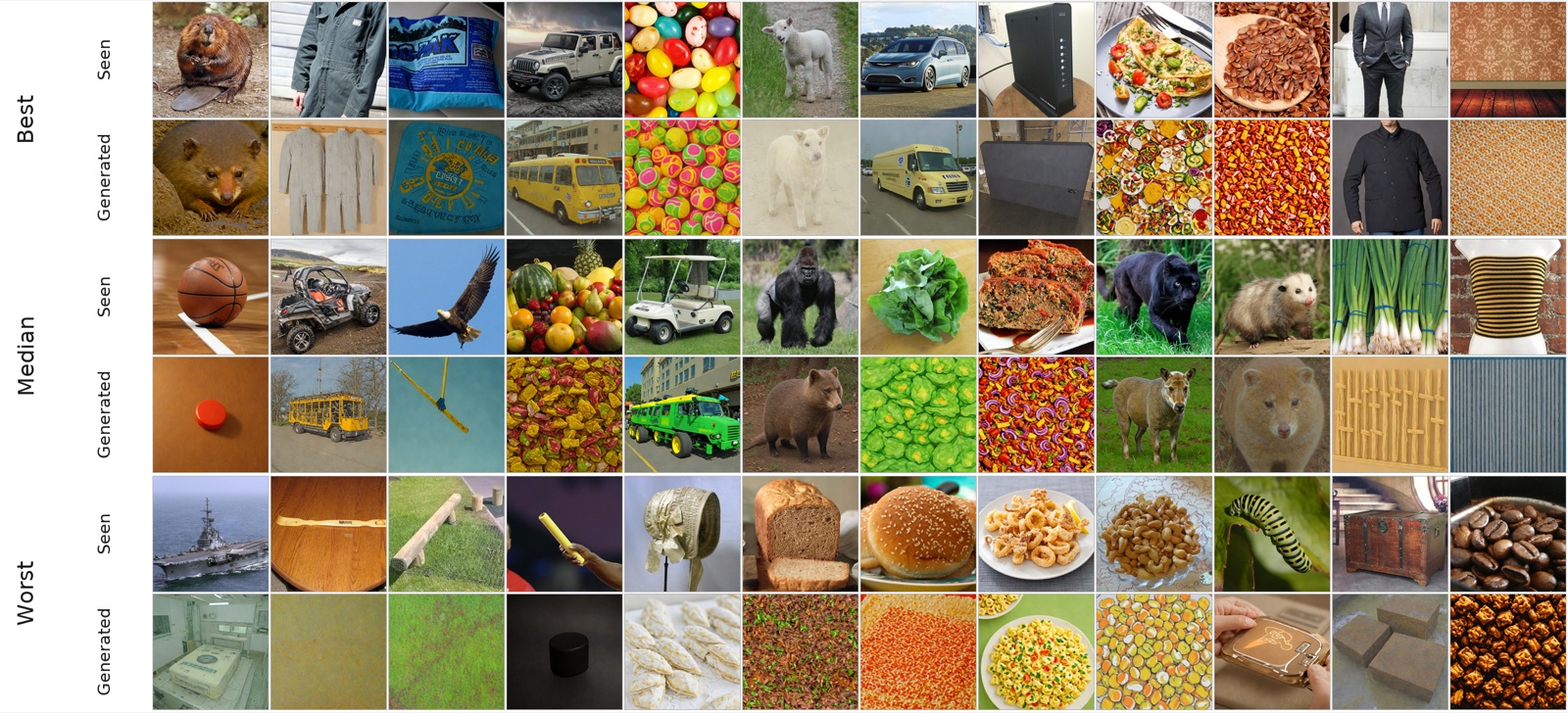}{Qualitative EEG image reconstruction results for sub-05, showing the best, median, and worst reconstruction cases.}{fig:supp_recon_sub05}
\suppqualitativefigure{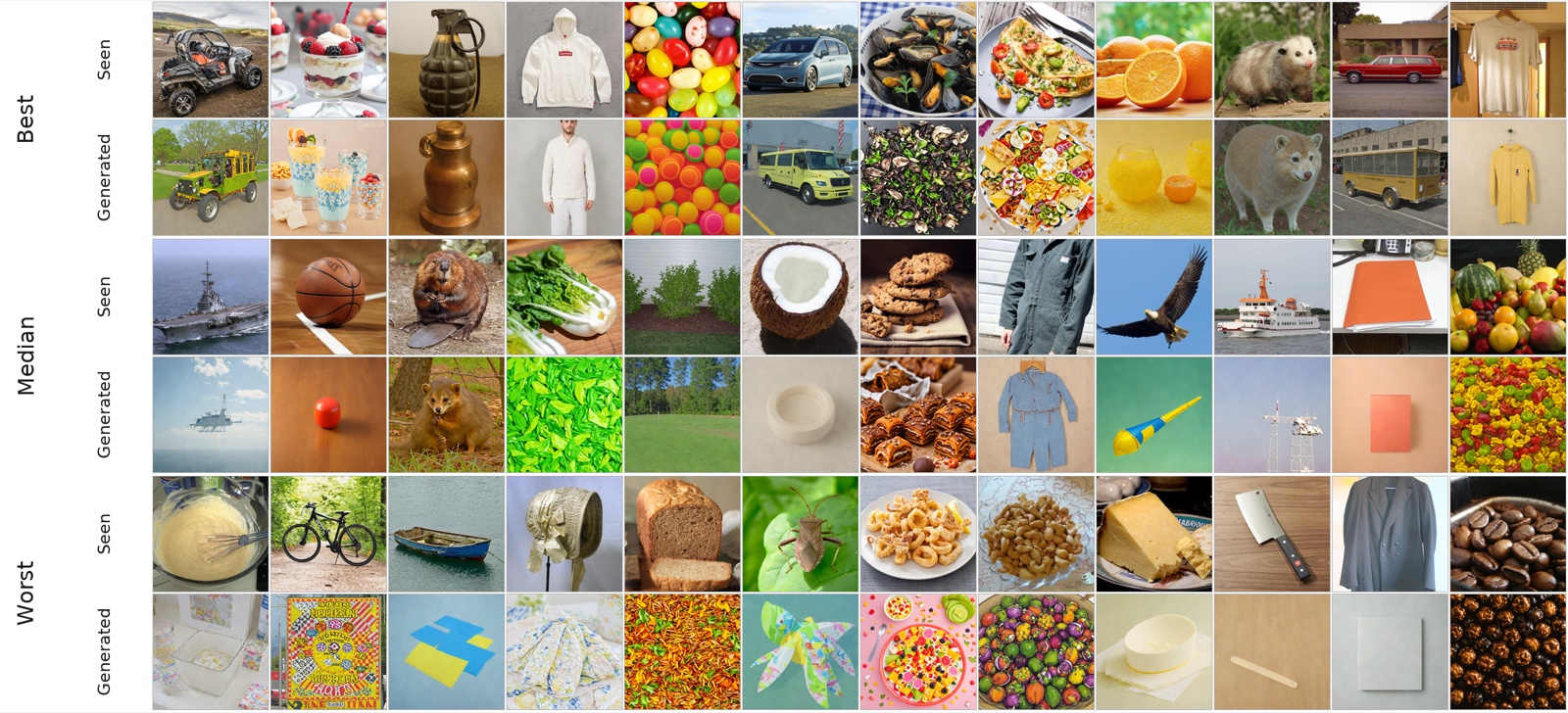}{Qualitative EEG image reconstruction results for sub-06, showing the best, median, and worst reconstruction cases.}{fig:supp_recon_sub06}
\suppqualitativefigure{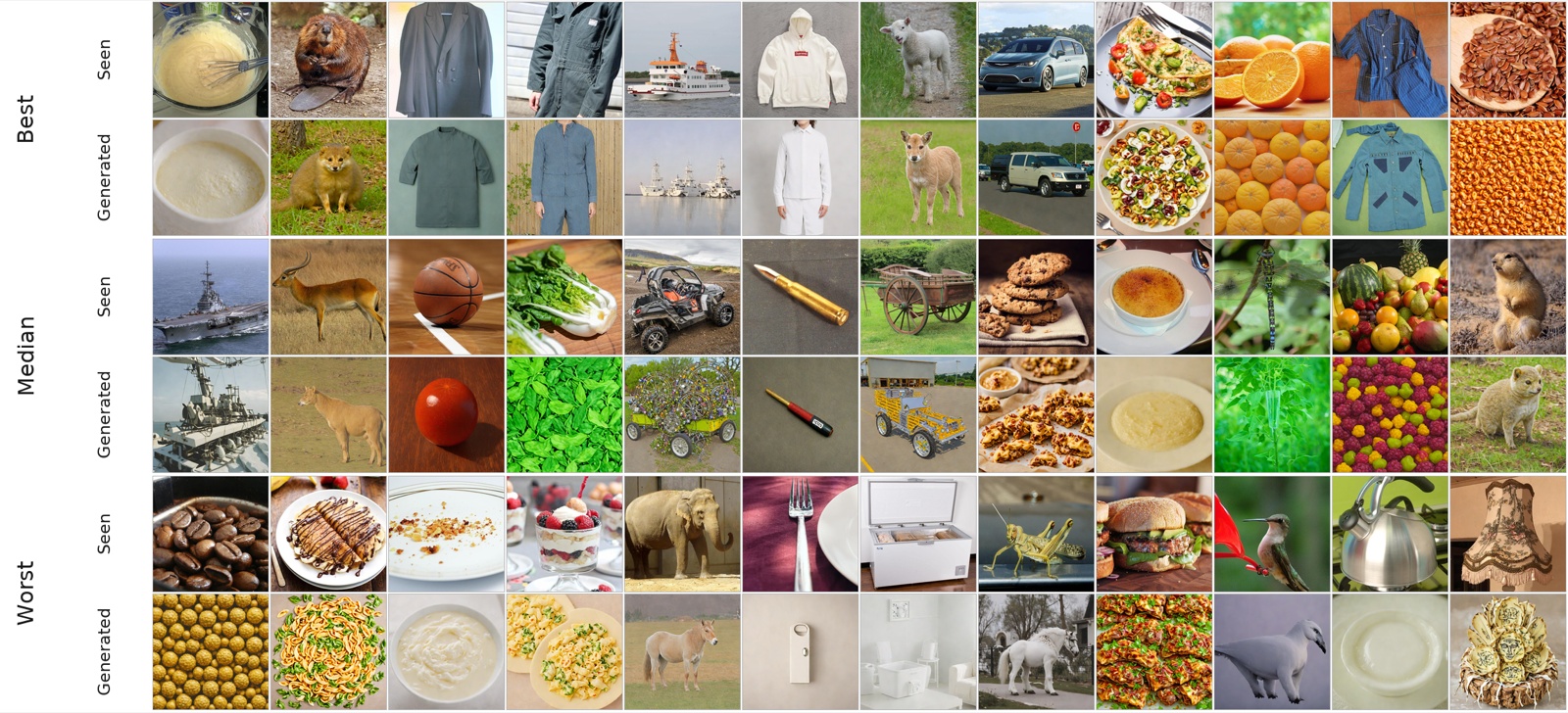}{Qualitative EEG image reconstruction results for sub-07, showing the best, median, and worst reconstruction cases.}{fig:supp_recon_sub07}
\suppqualitativefigure{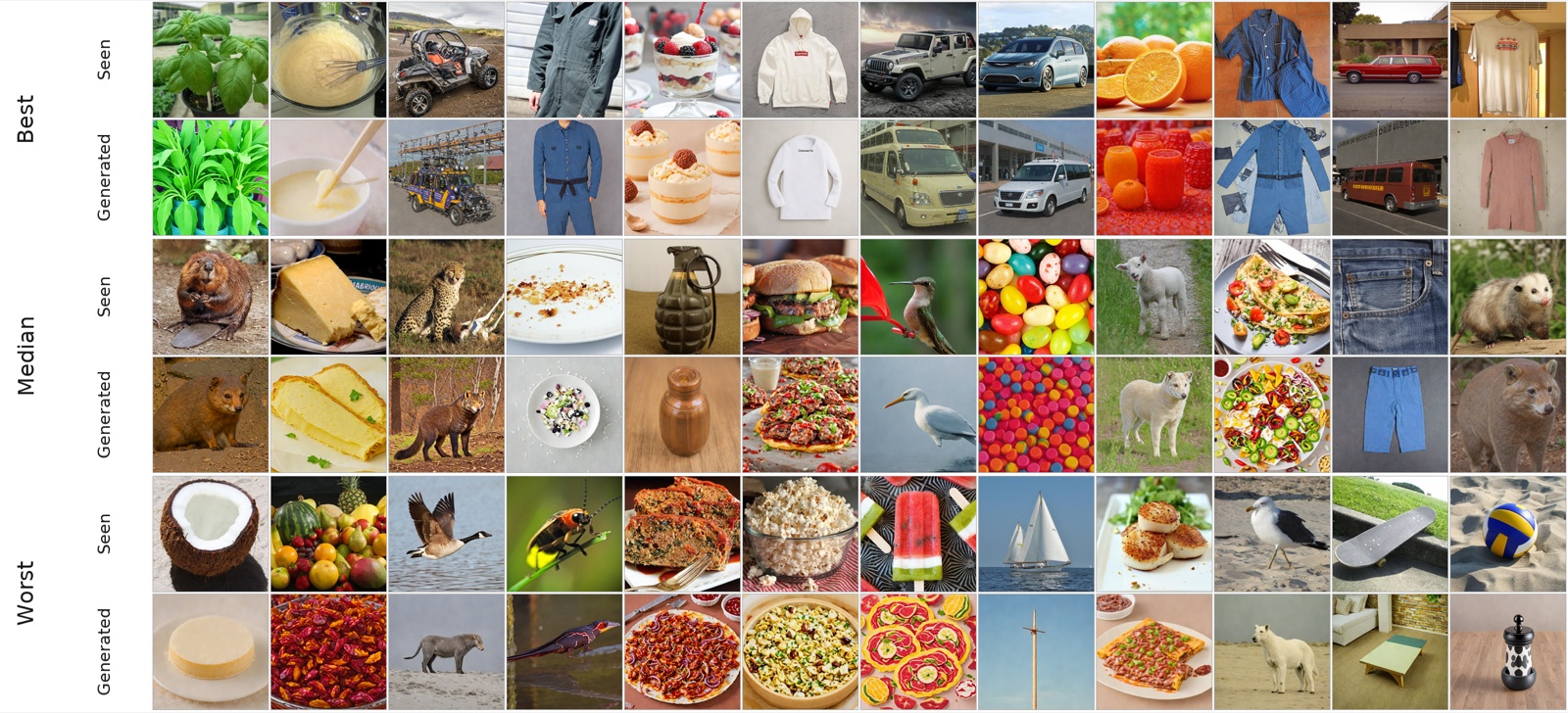}{Qualitative EEG image reconstruction results for sub-08, showing the best, median, and worst reconstruction cases.}{fig:supp_recon_sub08}
\suppqualitativefigure{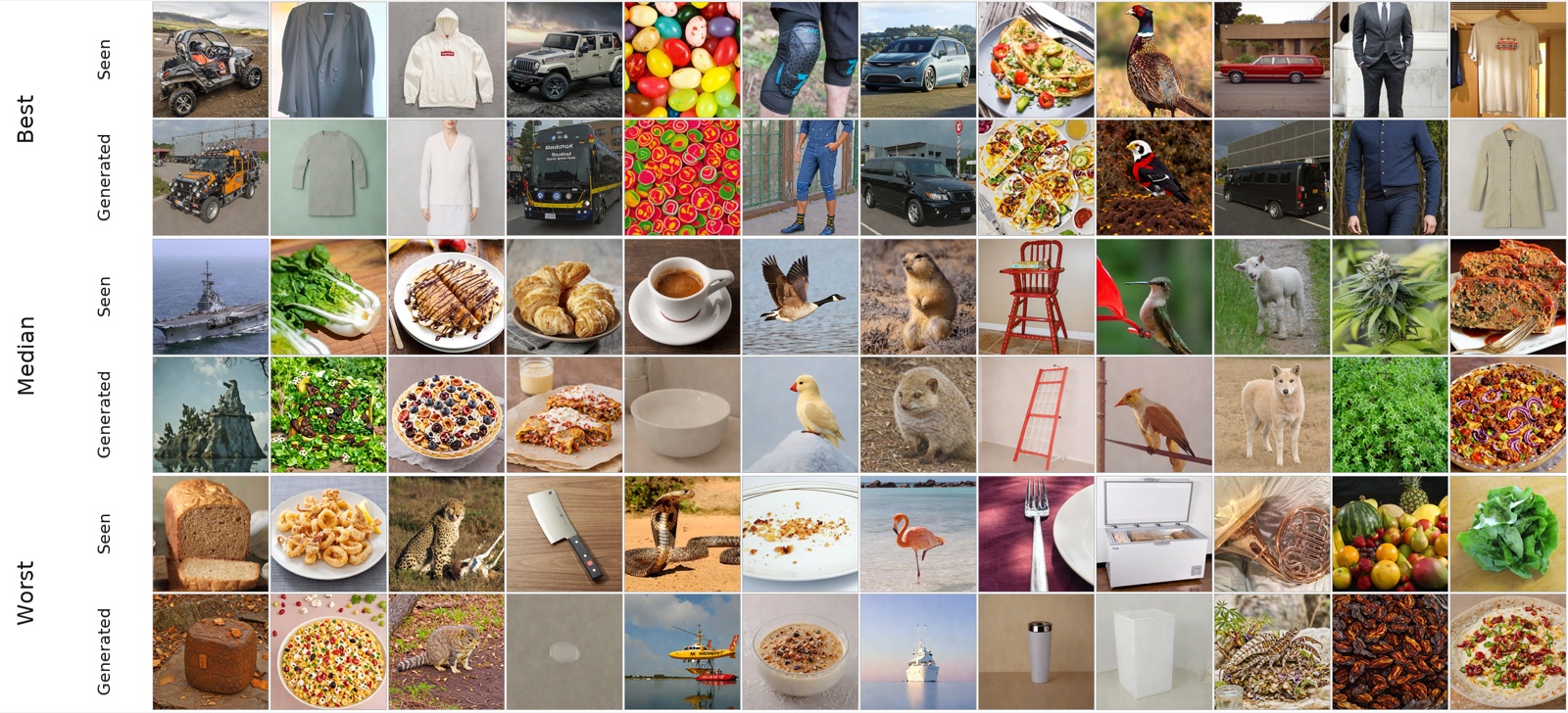}{Qualitative EEG image reconstruction results for sub-09, showing the best, median, and worst reconstruction cases.}{fig:supp_recon_sub09}
\suppqualitativefigure{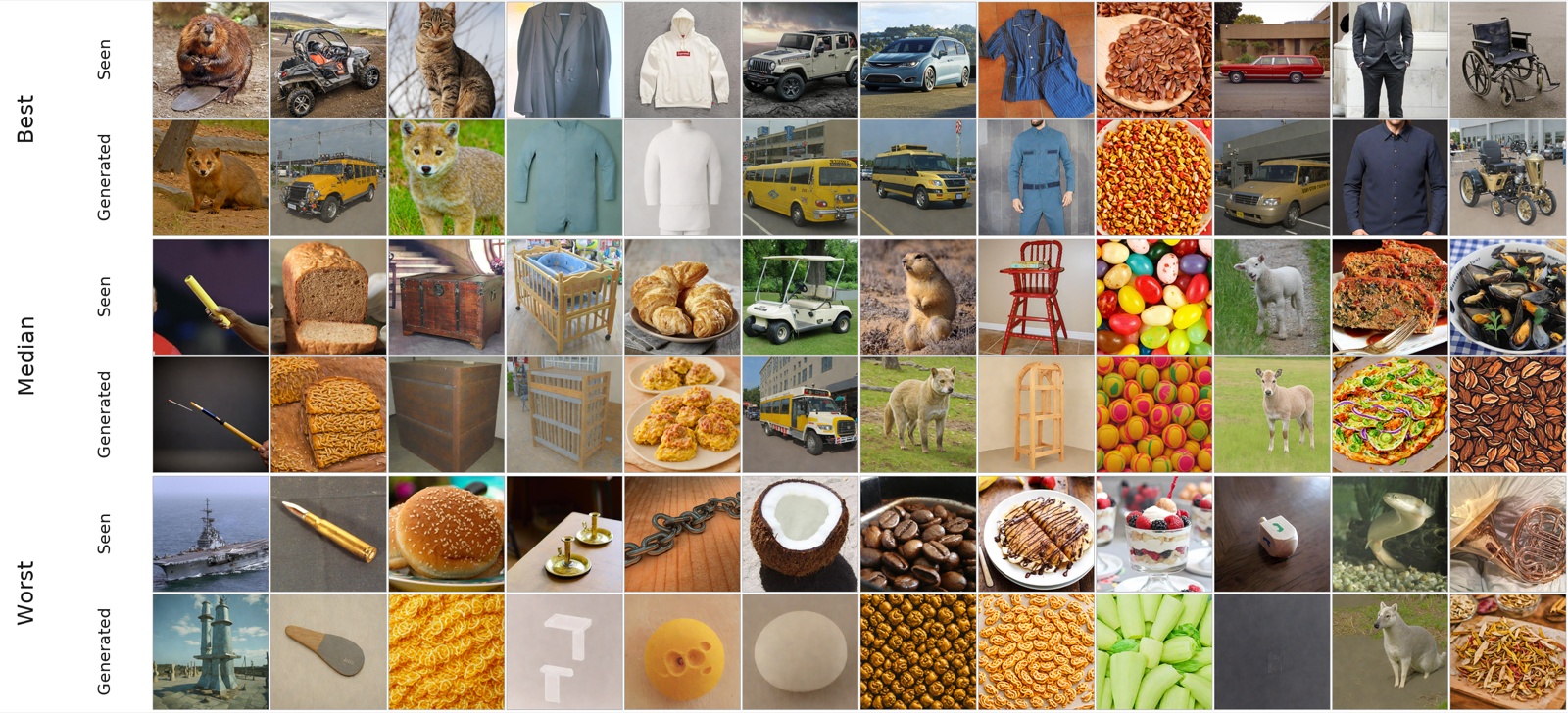}{Qualitative EEG image reconstruction results for sub-10, showing the best, median, and worst reconstruction cases.}{fig:supp_recon_sub10}

\subsection{EEG Captioning}
\label{sec:supp_qual_caption}

Figures~\ref{fig:supp_caption_sub01}--\ref{fig:supp_caption_sub10} show additional qualitative captioning examples on THINGS-EEG.
Each figure presents the best, median, and worst captioning results for one subject on the test set.
The examples cover a range of visual content and provide an overview of the generated descriptions across subjects.
It can be seen that the best captions accurately describe the main objects together with key attributes and relations, with limited hallucination.
Median captions remain fluent and capture the general scene, but may omit objects or describe certain attributes and relations imprecisely.
The worst captions are often generic or contain substantial object and attribute confusions, resulting in inaccurate semantic descriptions and a weaker correspondence between the generated text and visual content.

\vspace{18pt}

\suppqualitativefigure{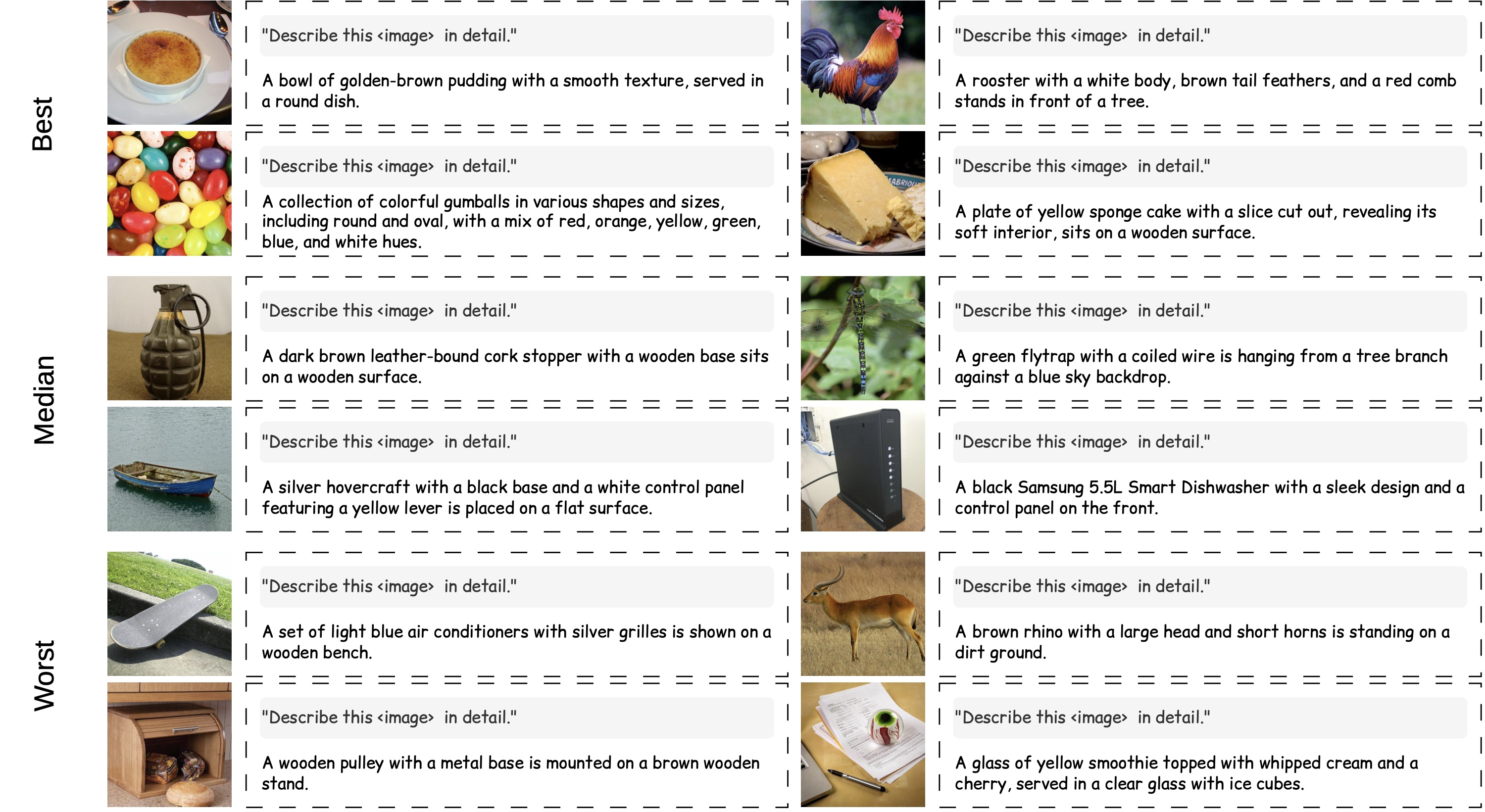}{Qualitative EEG captioning results for sub-01, showing the best, median, and worst captioning results.}{fig:supp_caption_sub01}
\suppqualitativefigure{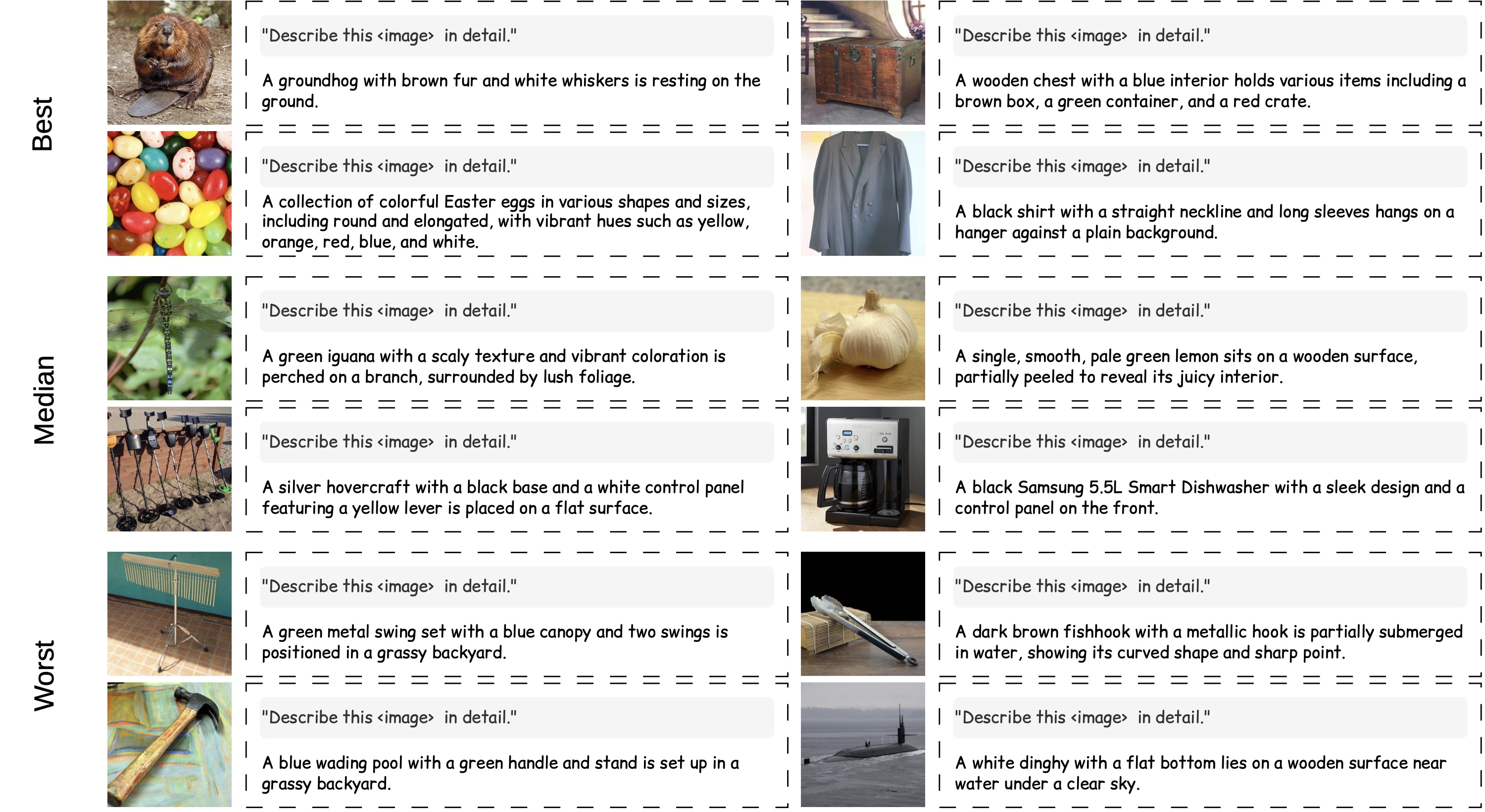}{Qualitative EEG captioning results for sub-02, showing the best, median, and worst captioning results.}{fig:supp_caption_sub02}
\suppqualitativefigure{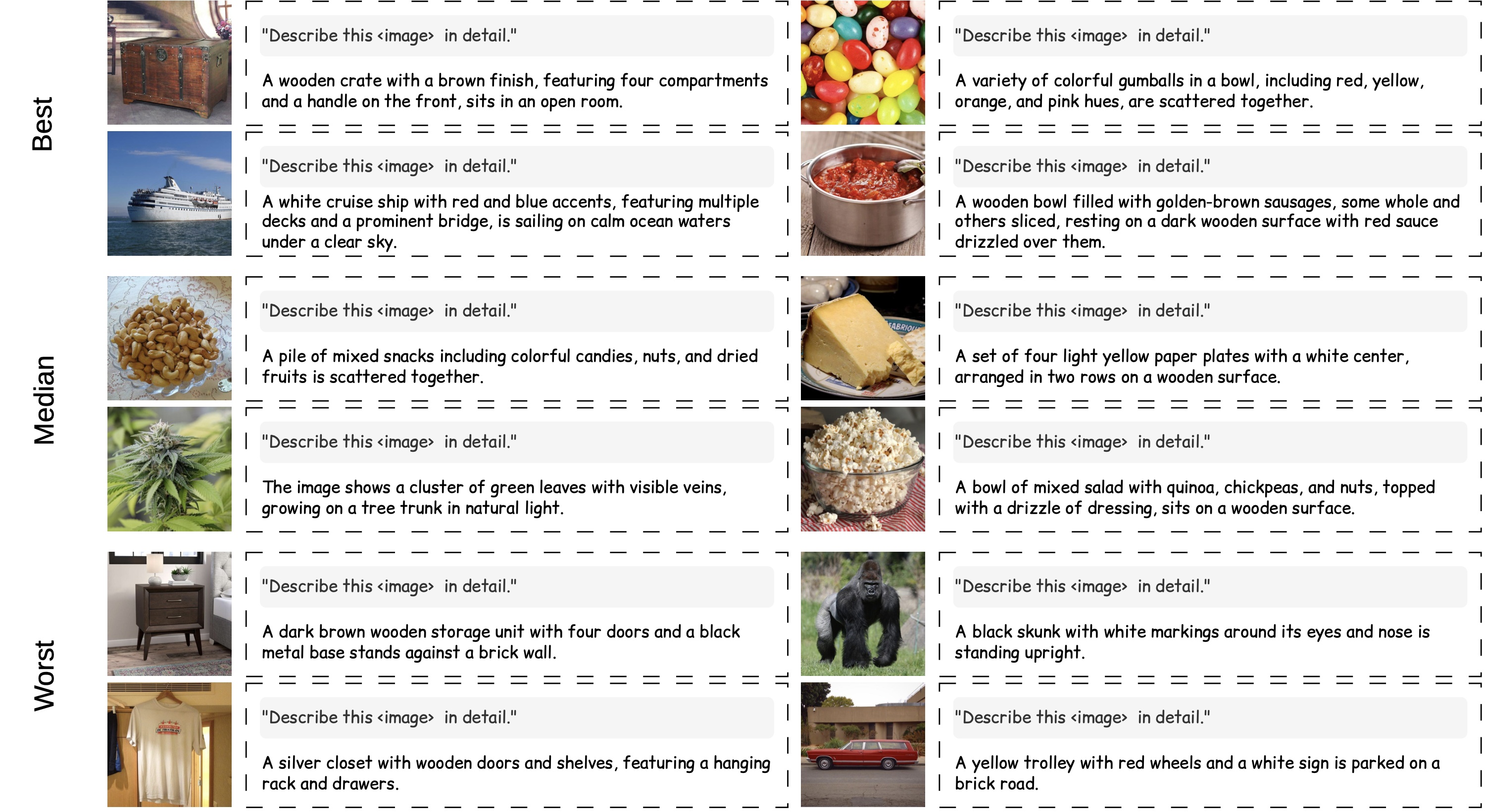}{Qualitative EEG captioning results for sub-03, showing the best, median, and worst captioning results.}{fig:supp_caption_sub03}
\suppqualitativefigure{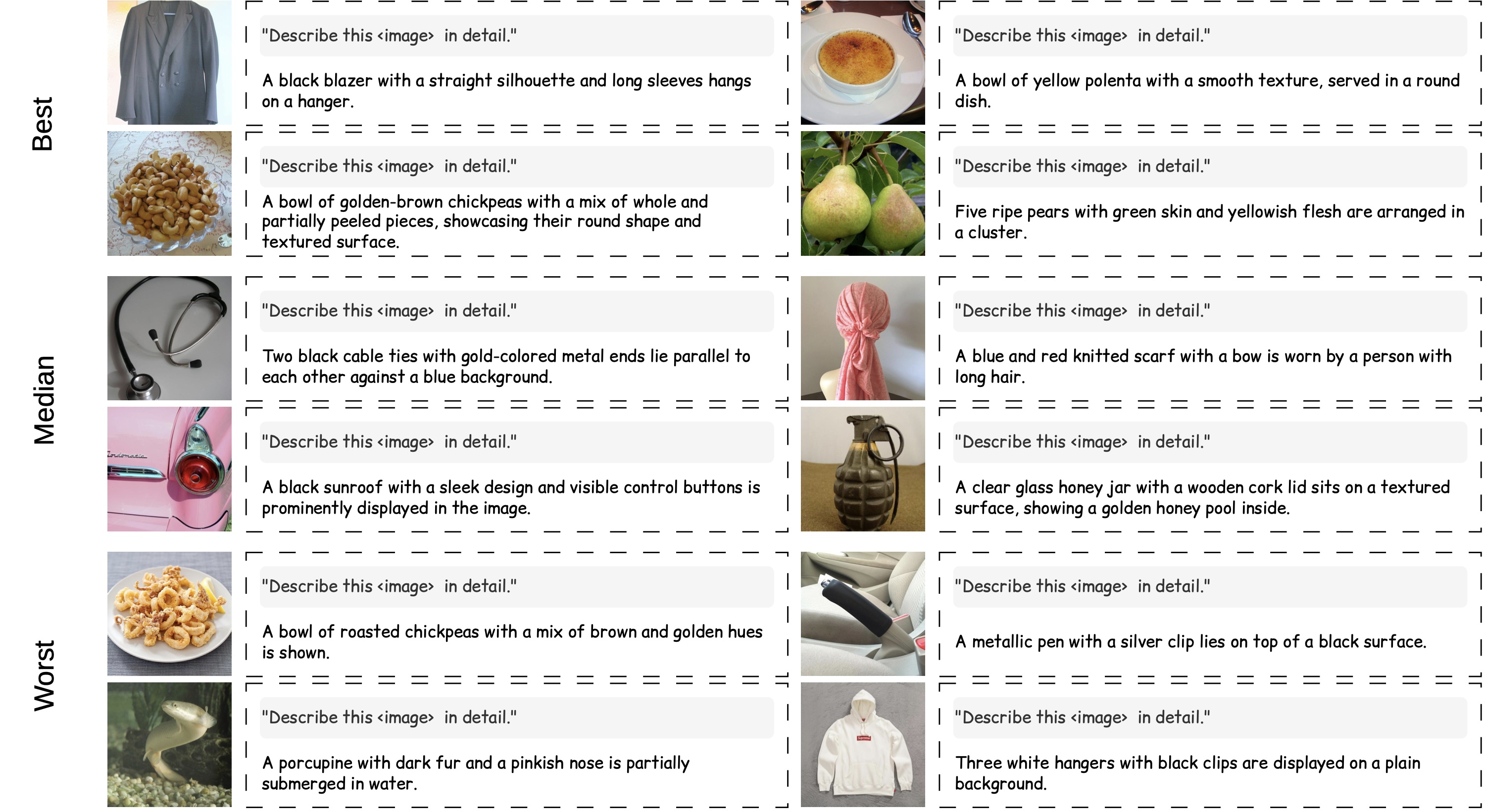}{Qualitative EEG captioning results for sub-04, showing the best, median, and worst captioning results.}{fig:supp_caption_sub04}
\suppqualitativefigure{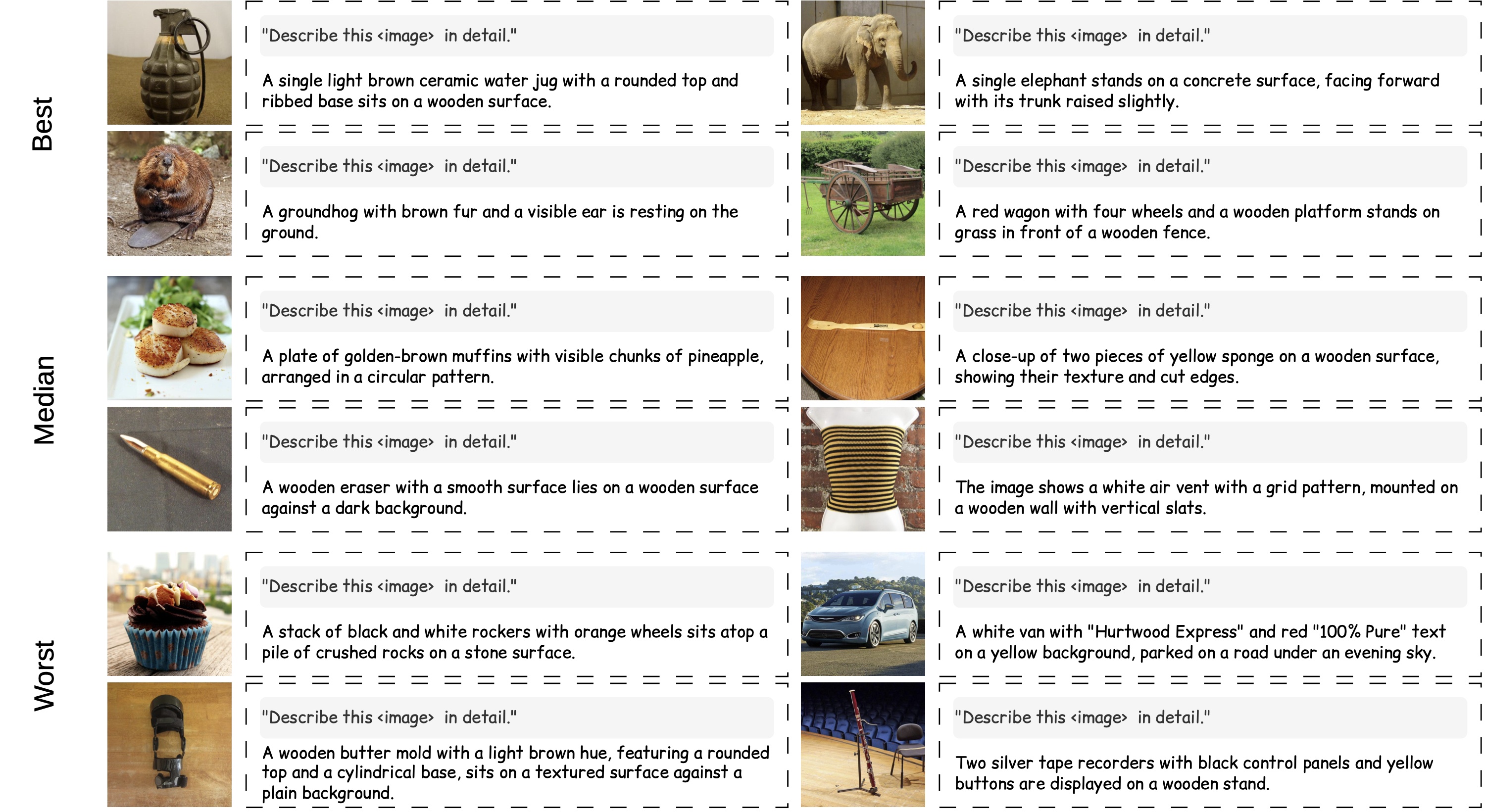}{Qualitative EEG captioning results for sub-05, showing the best, median, and worst captioning results.}{fig:supp_caption_sub05}
\suppqualitativefigure{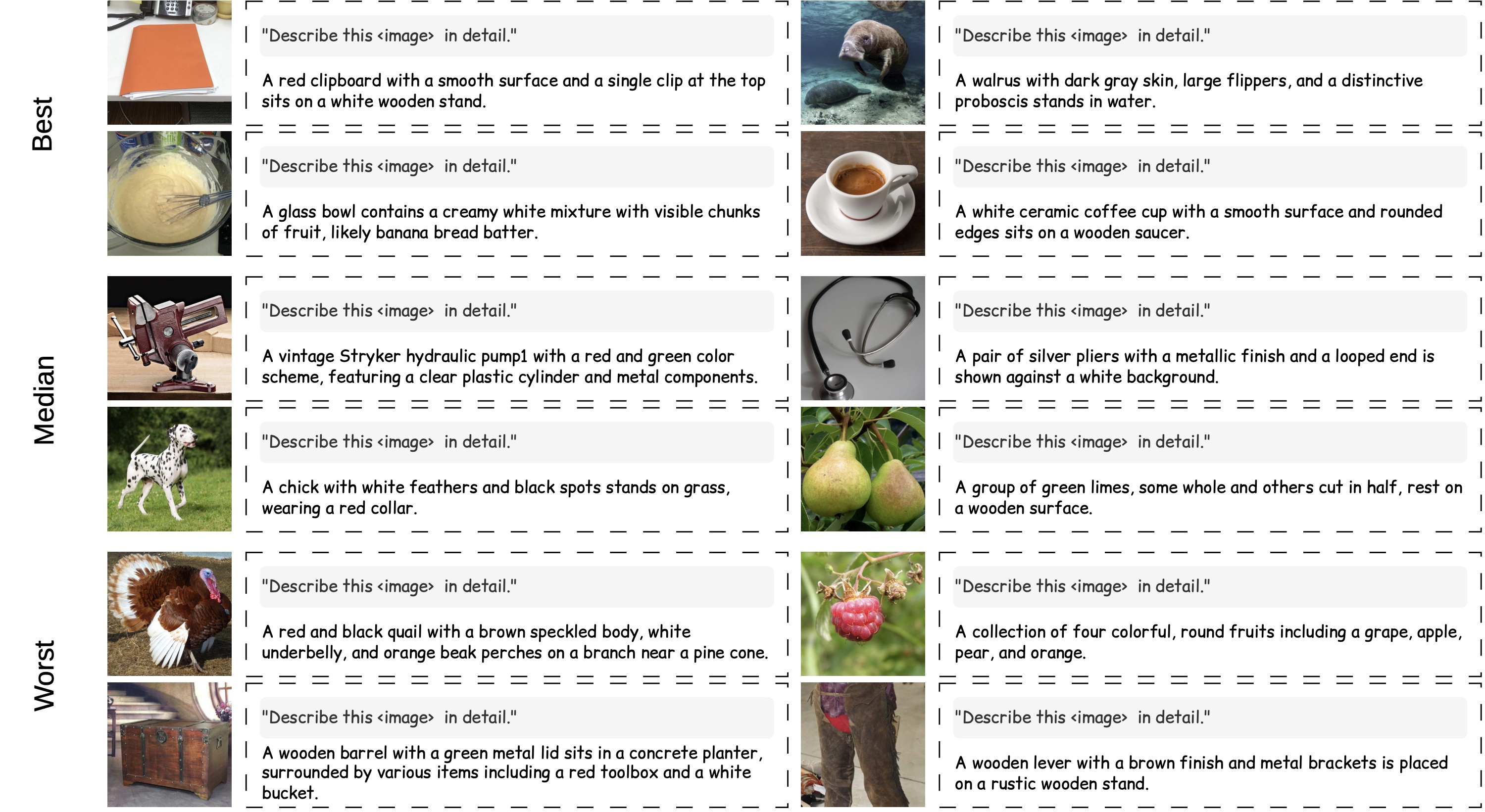}{Qualitative EEG captioning results for sub-06, showing the best, median, and worst captioning results.}{fig:supp_caption_sub06}
\suppqualitativefigure{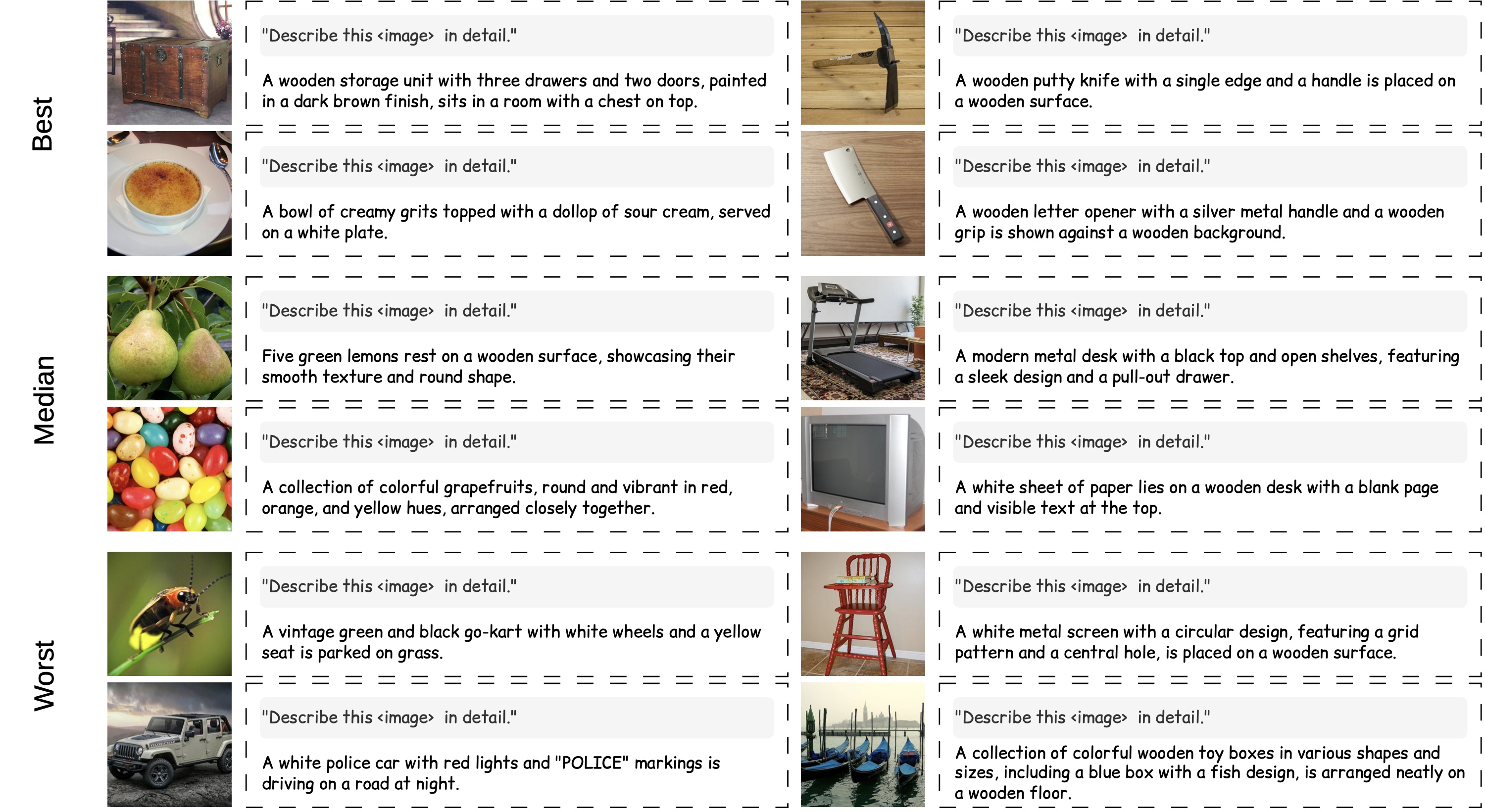}{Qualitative EEG captioning results for sub-07, showing the best, median, and worst captioning results.}{fig:supp_caption_sub07}
\suppqualitativefigure{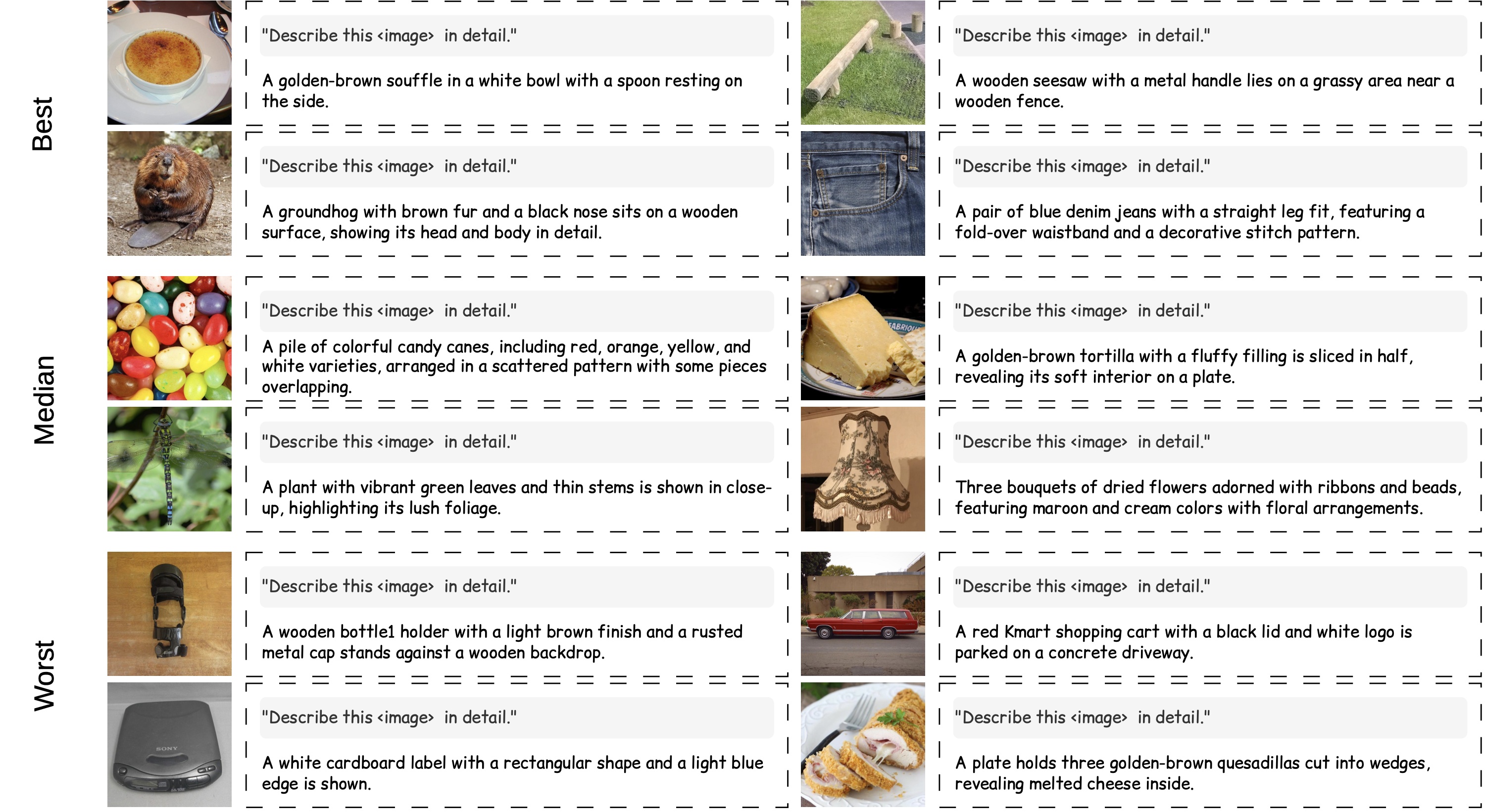}{Qualitative EEG captioning results for sub-08, showing the best, median, and worst captioning results.}{fig:supp_caption_sub08}
\suppqualitativefigure{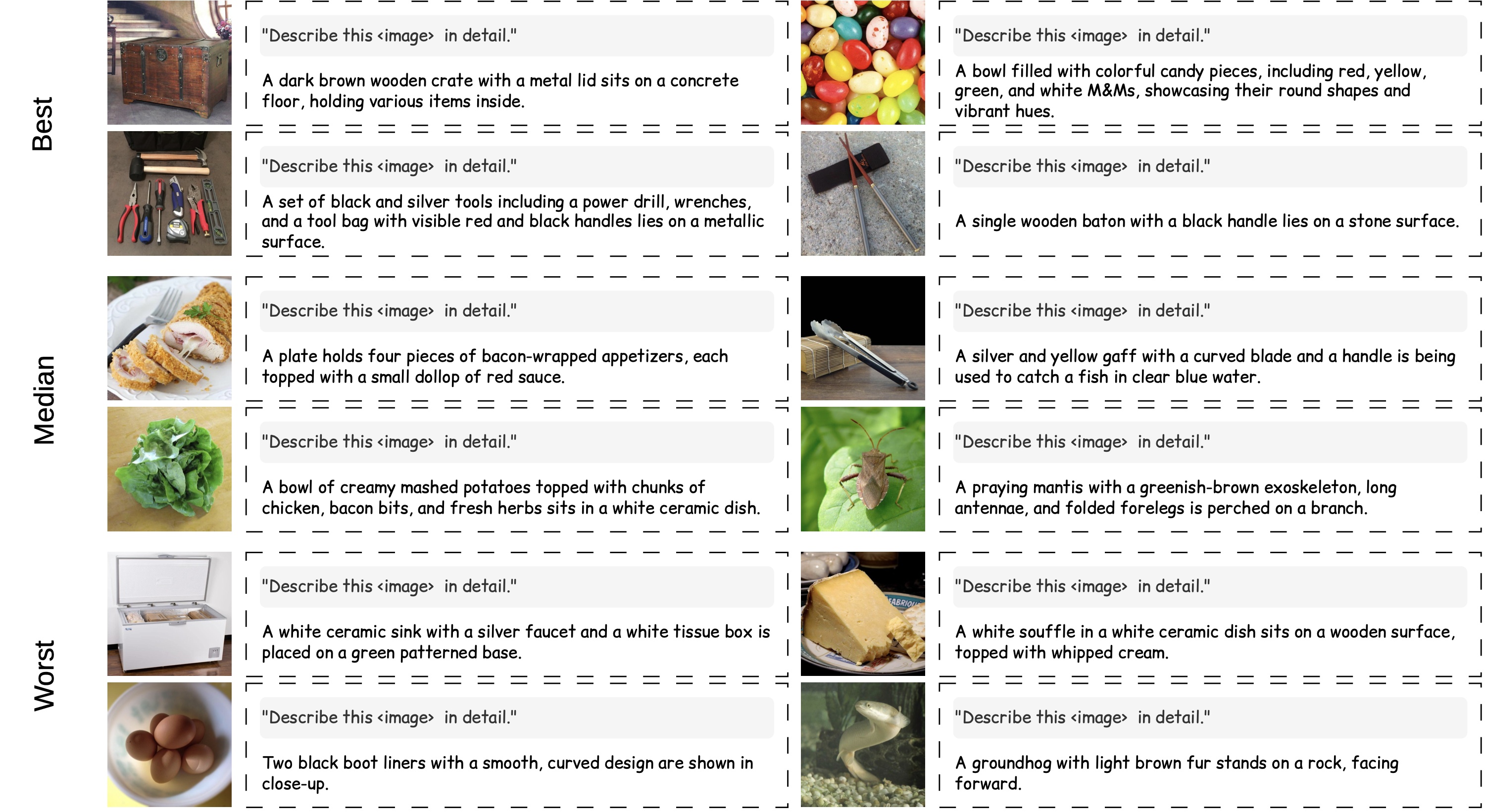}{Qualitative EEG captioning results for sub-09, showing the best, median, and worst captioning results.}{fig:supp_caption_sub09}
\suppqualitativefigure{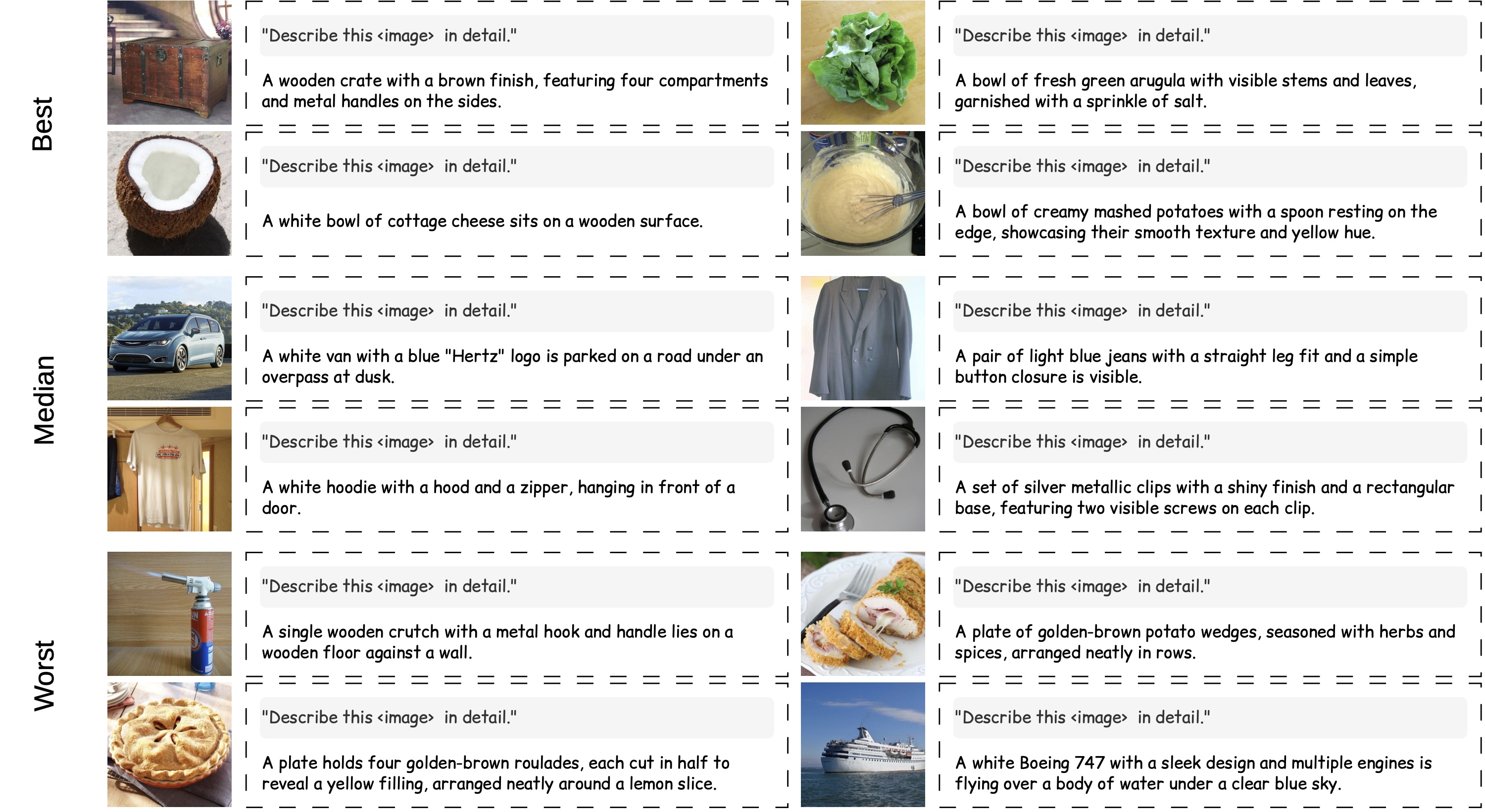}{Qualitative EEG captioning results for sub-10, showing the best, median, and worst captioning results.}{fig:supp_caption_sub10}

\end{document}